\documentclass[11pt]{article}

\usepackage[preprint]{acl}

\usepackage{times}
\usepackage{latexsym}

\usepackage[T1]{fontenc}

\usepackage[utf8]{inputenc}

\usepackage{microtype}

\usepackage{inconsolata}

\usepackage{graphicx}
\usepackage{amsmath,amssymb,amsthm,mathtools,mathrsfs}
\makeatletter
\renewcommand{\eqref}[1]{\textup{\tagform@{\ref{#1}}}}
\makeatother
\usepackage{microtype,booktabs,array}
\usepackage{algorithm,algpseudocode}
\usepackage{xcolor,hyperref,url,etoolbox,zref-savepos}

\makeatletter
\patchcmd{\ALG@doentity}{\noindent\hskip\ALG@tlm}{\noindent\hskip\ALG@tlm
	\parshape 2 \@totalleftmargin \linewidth
	\dimexpr\@totalleftmargin+\ALG@tlm\relax \dimexpr\linewidth-\ALG@tlm\relax}{}{}
\makeatother
\newtheorem{theorem}{Theorem}
\newtheorem{proposition}[theorem]{Proposition}
\newtheorem{lemma}[theorem]{Lemma}
\newtheorem{corollary}[theorem]{Corollary}
\theoremstyle{definition}
\newtheorem{definition}[theorem]{Definition}

\theoremstyle{remark}

\newcommand{\R}{\mathbb R}

\newcommand{\trans}{\mathsf T}
\newcommand{\Id}{\mathsf I}
\newcommand{\norm}[1]{\left\lVert #1\right\rVert}

\DeclareMathOperator{\src}{src}
\DeclareMathOperator{\dst}{dst}

\newcommand{\Types}{\mathcal V}
\newcommand{\Edges}{\mathcal E}
\newcommand{\Outputs}{\mathcal O}
\newcommand{\Syntax}{\mathscr S}
\newcommand{\Tests}{\mathcal A}
\newcommand{\Samples}{\mathcal Q}
\newcommand{\doi}[1]{\href{https://doi.org/#1}{\nolinkurl{#1}}}

\newcommand{\rev}[1]{{\leavevmode\color{black}#1}}
\title{Can Semantic Variables Run Without the Original Network? \\ Certificates and Complexity for Executable High-Level Programs}

\author{
	\textbf{Xin Zhang},
	\textbf{Hanyao Zeng},
	\textbf{Ruoyu Xu},
	\textbf{Victor S. Sheng}
	\\
	Department of Computer Science, Texas Tech University
	\\
	\small{\textbf{Correspondence:} \href{mailto:xin.zhang@ttu.edu}{xin.zhang@ttu.edu}}
}

\begin{document}
	\maketitle
	\begin{abstract}
		Variables derived from a neural network are often used to explain, monitor, and steer it because they predict its behavior well. However, such variables may miss information needed for subsequent calculations, and conclusions from them may be wrong without warning. We use a stricter test. A high-level program using only given semantic variables must run without the original network and reproduce its transitions and specified outputs. We investigate which candidate auxiliary variables to add and how to synthesize the program. The program must also update each added variable, so adding one may invalidate an existing selection. We provide a verifiable condition that yields a unique minimum selection from a dependency graph. In general, even if the system is a finite table, finding a minimum selection is NP-hard. If the test fails, a certificate indicates whether information is missing or the program class cannot express the update. Verifying this certificate only requires a few network evaluations. Of ten trained polynomial networks, seven passed with exact programs, and three were rejected. On the GPT-2 and SmolLM2 language models, the correlation between the logit difference before the last normalization and the output logit difference exceeds $0.97$, yet the former fails this test.
		
	\end{abstract}
	
	\section{Introduction}\label{sec:intro}
	
	Semantic variables gleaned from a neural network have been used to explain what the model is calculating \citep{brinkmann2024mechanistic}, monitor for deception \citep{goldowskydill2025deception}, and steer its output \citep{li2023inference}. They predict accurately, seemingly capturing the model's computation. However, accurate prediction does not equate to the model actually using them \citep{ravichander2021probing}. Causal abstraction demands more. These variables and their relationships must correspond to computations or interventions within the original network \citep{geiger2025causal}. But if this mapping can be arbitrarily complex, some computations might be done by the mapping itself \citep{sutter2025nonlinear}. An even more hidden helper is the network itself. While these variables are read and examined, the original network runs behind the scenes, quietly filling in the missing information, undetectable simply by looking at the accuracy of the predictions. \textit{Thus, two states may appear the same in these variables, but the network may give different results. Explanations and monitoring based on these variables may fail without warning. So, if we remove the network, leaving only these variables, can the computation continue? If not, what is missing, and how can we find it?}
	
	We study this problem within a fixed computational system, where each computational stage has a state domain and fixed state transitions. The Transformer can be written in this form at specified computational boundaries by preserving residual states, cached contents, and any other states required for subsequent computations. At each stage, we assume that semantic variables are given, along with a finite library of candidate auxiliary variables and a finite set of permissible program forms. The variables in the library can all be computed from the current state. Our goal is to select the state that must be retained and synthesize explicit update and output rules, allowing the resulting high-level program to run without calling the remaining computations of the original system, while reproducing the specified state transitions and outputs. The meaning of the semantic variables is given, while candidate variables cannot call the next state transition of the original system, the remaining computations of the decoder, or separately trained alternatives. Semantic variables can come from any probing method or concept discovery method. Our procedure verifies whether they can be completed into an executable high-level program.
	
	There are two different types of failures that must be distinguished. The first is when the retained semantic variables and auxiliary variables lack information needed for subsequent calculations. Because the high-level program can only see the retained variables, not the complete state of the original system, if two complete states are identical in these variables, but the next values or outputs should be different, the high-level program cannot know which result to give. Therefore, finding two such states proves that simply retaining these variables is insufficient. We call such a pair of states a \textit{counterexample} and use it to select auxiliary variables. The second type is when there is enough information, but the allowed high-level programs cannot express the necessary update rules. In this case, only the coefficients in the update rules are undetermined. If the high-level program calculates incorrectly in a certain state, then that state is a counterexample, and a condition will be imposed on the coefficients. If these conditions contradict each other, it means that adjusting the coefficients will not work. 
	
	Some works extract independently runnable programs from networks, such as extracting automata from recurrent networks using counterexamples \citep{weiss2018extracting}, or rewriting small Transformers into readable programs \citep{huang2026discovering}. They extract the entire program, while we ask whether the given semantic variables are sufficient, and if not, what needs to be added. \citet{vafa2024evaluating} also use paired inputs for testing and find that even models with very accurate probes may still have internal states that do not match the true state. Their test requires prior knowledge of the true state machine. \citet{massidda2026learning} and \citet{zhu2026constructive} also add variables to incomplete high-level descriptions. Our added variables must also be updated by the high-level program itself. Interpretability research already has complexity results \citep{adolfi2025computational} and provable guarantees \citep{gross2024compact,hadad2026formal}. Our counterexamples answer another question, why a set of variables is insufficient.
	
	Previous work studies how to simplify systems without changing results. \citet{dean1997model} prove that when choosing from Boolean variables, the minimum selection is unique. If states can be merged freely, there is only one simplest merging, computable in polynomial time on finite systems \citep{paige1987three}. However, our auxiliary variables must come from given candidates. The high-level program cannot call the original system, so it must calculate their next values itself. Thus, there may be more than one minimum selection. Even if the system is a finite table, finding one is NP-hard. Without the update requirement, this hardness is long known from finding minimum keys in databases \citep{lucchesi1978candidate}, and our hardness comes from the update requirement. Selecting database columns that distinguish every row also requires comparing rows \citep{birnick2020hitting}, \textit{but adding an extra column there does no harm, while retaining an extra auxiliary variable here might break a high-level program that would otherwise work.} Our exclusion of auxiliary variables relates to the tool Houdini \citep{flanagan2001houdini}, using counterexamples to find update rules comes from program synthesis \citep{jha2010oracle}, a bound on the number of verifications also appears for polynomial invariants \citep{sharma2013data}, and verification relates to \citet{ravanbakhsh2015counterexample} and \citet{10.1007/10722167_15}. Our results concern which auxiliary variables must be retained to reproduce specified state transitions and outputs without the original system. They show when the minimum selection is unique and when it is hard to find.
	
	Our main contributions are fourfold. \textbf{First,} we can determine, with a finite number of runs, whether the inability of the high-level program to reproduce subsequent operations of the original system is due to missing information in the retained variables or an inability to express update rules in the given program forms. We call the evidence from these runs a \textit{certificate}. Verification across the entire state domain is only required to prove that a high-level program can replace the original system. When calculating unknown coefficients, we need this verification at most one more time than the number of coefficients. \textbf{Second,} we provide a testable condition under which the minimum selection of candidate auxiliary variables is unique and can be directly calculated. \textbf{Third,} we find the dividing line between easy and difficult auxiliary variable selection. If only one candidate auxiliary variable can distinguish each pair of states whose results should be different, the minimum selection can be found in linear time, or it can be determined that it does not exist. When there are two distinguishing variables, the problem becomes NP-complete, even if only one auxiliary variable is needed for accurately calculating semantic variables. \textbf{Fourth,} some operations in the decoder can only be calculated to a certain precision. In this case, we only require that the error of the high-level program does not exceed a pre-defined size. The process of finding update rules using counterexamples will eventually end, and the number of verifications also has a clear upper limit. If it can also be proven that the retained variables will not exceed a pre-defined range during operation, then the output error after a finite number of steps also has an upper limit. We conducted experiments on systems with polynomial state transitions, systems written as finite tables, trained networks, and two language models, GPT-2 and SmolLM2. On these two language models, the correlation between the logit difference read before the last normalization and the output logit difference is above $0.97$. However, our certificates show that the latter cannot be reproduced using only the former and a slope-bounded readout, and the squared state norm that makes this readout exact cannot be updated across the last MLP layer with a bounded slope.
	
	\section{The discovery problem}\label{sec:problem}
	\subsection{Fixed computation and supplied semantics}
	Let $(\Types,\Edges)$ be a finite directed graph where vertices are computational stages (types) and edges are transitions. The state domain of type $v\in\Types$ is a non-empty set $X_v\subseteq\R^{n_v}$, where $n_v$ is the state dimension. Each edge $e$ has a source $\src(e)$, a destination $\dst(e)$, and a fixed map $F_e:X_{\src(e)}\longrightarrow X_{\dst(e)}$. In Transformers, a type combines layer, token position, and cache size. Edges represent original or intervened layer computations. If a run returns to the same type, a cycle forms. A finite decoder run can also be unfolded into an acyclic graph. After unfolding, each type gains one copy per step, so the number of verifications increases at most linearly. If the cycle is kept, the number in Theorem~\ref{thm:greatest} does not increase. If coefficients are shared across steps, the number in Theorem~\ref{thm:exact} does not increase. 
	
	Each type has a fixed semantic map $s_v:X_v\to\R^{m_v}$, which calculates semantic variables where $m_v$ is their number. If semantic labels only exist on prompt states, many maps fit these labels, but they differ on nearby or intervened states. However, guarantees must cover entire state domains, so $s_v$ is assumed given and correct on all of $X_v$. The set $\Outputs\subseteq\Types$ also has specified outputs $r_v:X_v\to\R$, called responses. For decoders, the response can be the log-probability difference between two tokens.
	
	Each type has a given library of functions $f_{v,j}:X_v\to\R$, $j=1,\ldots,N_v$, each calculating a candidate auxiliary variable. When writing them, only the current state and specified basic operations are allowed. They cannot call original transitions, remaining decoder computations, or separately trained alternatives. A selector $J=(J_v)_{v\in\Types}$ picks auxiliary variables by indices $J_v\subseteq\{1,\ldots,N_v\}$ and defines an extractor $\alpha^J_v(x)=\bigl(s_v(x),(f_{v,j}(x))_{j\in J_v}\bigr),\; d_v=m_v+|J_v|$, where $x\in X_v$. The extractor calculates all $d_v$ retained variables. We also call them coordinates. A candidate auxiliary variable is also called an optional coordinate or a feature. Appendix~\ref{app:specification} lists all notation.
	
	\subsection{State sufficiency and executable formulas}
	\begin{definition}[Admissible selector]\label{def:admissible}
		A selector $J$ is admissible if there are deterministic update maps $g_e$ and readout maps $o_v$ defined on the images of the corresponding extractors such that
		$
		\alpha^J_{\dst(e)}\circ F_e=g_e\circ\alpha^J_{\src(e)},
		\; r_v=o_v\circ\alpha^J_v\;(v\in\Outputs).
		$
		These maps may be arbitrary functions.
	\end{definition}
	For a selector to be admissible, the retained variables must determine their next values (called closure) and specified outputs, but executable formulas are not required. The reason Definition~\ref{def:admissible} allows arbitrary maps is to distinguish two cases, one where no map works because information is missing and one where a map works but given programs cannot express it. Selectors are compared by inclusion for each type.
	
	Program templates are given by a finite set $\Syntax$. Each template $S\in\Syntax$ specifies a selector $J(S)$, update expressions $g^S_e(z;\theta)$, and output expressions $o^S_v(z;\theta)$, all without loops or branches, where $z$ denotes the retained variables and $\theta\in\R^{p_S}$ denotes all $p_S$ unknown coefficients. Each expression is affine in $\theta$ but can be nonlinear in $z$, so once a state fixes $z$, the conditions on $\theta$ are linear. For example, it can be a linear combination of monomials in $z$, and different edges can share coefficients. Basic operations must also be defined on the given domains.
	
	Each template has a declared cost $c(S)$. For example, we first compare the largest number of auxiliary variables retained in any type. If equal, we compare total operations. Every unknown coefficient is included in the cost, even if fitted to zero. Therefore, for a lower cost, a template with fewer coefficients must be written. If two templates have the same cost, they are ranked by a fixed computable order. The minimum cost is always relative to these templates. 
	
	\section{Discovering which coordinates can be retained}\label{sec:fibers}
	For states $x,x'\in X_v$ with $s_v(x)=s_v(x')$, let $\Delta_v(x,x')=\{j:f_{v,j}(x)\ne f_{v,j}(x')\}$ represent the candidate auxiliary variables that distinguish them, and let $b_{v,j}\in\{0,1\}$ represent whether candidate $j$ is selected. If an edge $e:v\to w$ gives $s_w(F_e(x))\ne s_w(F_e(x'))$, every admissible selector satisfies $\bigvee_{j\in\Delta_v(x,x')} b_{v,j}$. When $v\in\Outputs$ and $r_v(x)\ne r_v(x')$, it satisfies the same clause. If, after this transition, candidate $f_{w,k}$ differs between them, the clause becomes $\neg b_{w,k}\ \lor\ \bigvee_{j\in\Delta_v(x,x')} b_{v,j}$. If empty, the disjunction is false. Therefore, when no candidate distinguishes them, if $f_{w,k}$ differs, it cannot be selected, and if a semantic variable or response differs, no selector is admissible. These clauses are dual-Horn, with at most one negated variable, and independent of the update formulas.
	
	\begin{theorem}[State-pair characterization]\label{thm:pair}
		A selector is admissible if and only if it satisfies every clause $\bigvee_{j\in\Delta_v(x,x')} b_{v,j}$ and $\neg b_{w,k}\ \lor\ \bigvee_{j\in\Delta_v(x,x')} b_{v,j}$ obtained from the stated domains, edges, and responses. Admissible selectors are closed under componentwise union. If any exists, there is a unique greatest admissible selector.
	\end{theorem}
	By Lemma~\ref{lem:factor}, admissibility requires that each successor coordinate and response be constant on every fiber, where a fiber is the set of states with the same extracted value. Closure under union holds because combining the states of two admissible selectors determines their successors. Closure under intersection may fail, so the existence of a greatest admissible selector does not imply the existence of a least one. This requirement uses the library only through the fibers and the equality of successor values. Therefore, replacing a feature with an injective function of it, such as replacing $f_{v,j}$ with $f_{v,j}^3$, changes no fiber or successor condition, and state sufficiency is independent of how the feature is encoded.
	
	A \emph{fiber verifier} either proves these conditions or returns a witness pair of two states with the same extracted value but different values on some required successor coordinate or response, and indicates in which quantity they differ. Algorithm~\ref{alg:selector} in Appendix~\ref{app:fibers} starts from the entire library and deletes an optional coordinate for each witness.
	
	\begin{theorem}[Greatest admissible selector]\label{thm:greatest}
		Assume the fiber verifier is sound, complete, and terminating. Algorithm~\ref{alg:selector} returns the greatest admissible selector, or correctly reports that none exists. With $N=\sum_vN_v$, it uses at most $N+1$ verifier calls. Each deleted coordinate does not belong to any admissible selector.
	\end{theorem}

	Throughout the algorithm, every admissible selector stays in the current one. Since a witness pair agrees on the retained variables, it agrees on any subset. Therefore, if the difference is in a candidate variable, it appears in no admissible selector. If it is in a required quantity, all selectors are excluded. This is the Houdini argument \citep{flanagan2001houdini}, but with functional-dependence clauses. If several witness pairs share the same retained variables and differ only in candidates, these can be deleted together. After deletion, the remaining requirements must be rechecked, because another quantity may become undetermined. Deleting one by one is just a convenient implementation. Appendix~\ref{app:fibers} gives proofs and an example where an extra variable breaks closure. The deletion record also reveals what the library misses. Its first witness pair agrees on all semantic and library quantities, so its difference is undetectable by any selection.
	
	This procedure only confirms state sufficiency, and does not synthesize $g_e$. A smaller selector might admit a simpler executable program than the greatest one. The bound $N+1$ counts verifier calls, excluding the cost of finding witnesses. Exact verification is achievable for polynomial systems on semialgebraic domains, but we do not assume it for general decoders.
	
	\section{Exact synthesis of the update program}\label{sec:exact}
	\subsection{Coefficient constraints from single states}
	A template $S$ is fixed. Since the template fixes the extractor, and the expressions are affine in $\theta$, for every equation required by Definition~\ref{def:admissible}, we define its residual as
	\begin{equation}\label{eq:linearidentity}
		\begin{gathered}
			R_a(x;\theta)=u_a(x)^\trans\theta-y_a(x)=0,\\
			x\in D_a,\ a\in\Tests_S,
		\end{gathered}
	\end{equation}
	where $D_a$ is the source domain, $u_a:D_a\to\mathbb{R}^{p_S}$ is a fixed function giving the multipliers, $y_a:D_a\to\mathbb{R}$ is a fixed function giving the target, and the finite set $\Tests_S$ numbers all required next values and responses. Coefficient sharing between equations is reflected in the rows $u_a$. There is no assumption that closure holds for the entire library.
	
	An \emph{identity verifier} either confirms every equation in \eqref{eq:linearidentity}, or returns a pair $(a,x)$ with nonzero residual. The returned pairs are denoted $\Samples$, and their equations are combined into $M_{\Samples}\theta=y_{\Samples}$, one row per pair. The inner loop solves this finite linear system. If it is inconsistent, the template is rejected, and otherwise a solution is proposed and the verifier is called again. The complete procedure is in Algorithm~\ref{alg:program} in Appendix~\ref{app:exact}.
	
	\begin{theorem}[Finite exact synthesis]\label{thm:exact}
		Assume exact coefficient arithmetic and a sound, complete, terminating identity verifier. For a template with $p_S$ coefficients, the inner loop terminates after at most $p_S+1$ verification calls. It returns a program satisfying Def.~\ref{def:admissible}, or a finite inconsistent subsystem of \eqref{eq:linearidentity}. A rejection certificate uses at most $p_S+1$ scalar equations and a vector $\lambda$ with
		$
		\lambda^\trans M_{\Samples}=0,
		\; \lambda^\trans y_{\Samples}\ne0.
		$
	\end{theorem}
	
	Each rejected proposal yields an equation not valid throughout the current affine solution set. Therefore, after at most $p_S$ strict dimension reductions, the next verification call either accepts or proves inconsistency. \rev{The accepted coefficients are not necessarily unique, and} a proof is given in Appendix~\ref{app:exact}.
	
	\subsection{Cost-ordered discovery and its computable case}
	When an exact fiber verifier is available, impossible selectors can be eliminated first using Algorithm~\ref{alg:selector}. The remaining templates are then considered in nondecreasing order of cost, skipping those excluded by certified state-pair clauses. The synthesis loop is run for each remaining template until a verified program is found or all templates are rejected. The first verified program is returned. If every template is rejected, the resulting witness pairs and inconsistency certificates constitute the rejection record. \rev{The deletion phase is an optional, sound preprocessing step, so omitting it maintains correctness and completeness.}
	
	\begin{theorem}[Minimum-cost discovery]\label{thm:minimum}
		Under the hypotheses of Theorem~\ref{thm:exact}, and with sound preprocessing when used, cost-ordered search returns a minimum-cost exact program in $\Syntax$ whenever one exists, and otherwise rejects the entire declared syntax. It uses at most $\sum_{S\in\Syntax}(p_S+1)$ identity-verifier calls in addition to any fiber checks. If the domains are semialgebraic over the real algebraic numbers and all transitions, supplied functions, and templates are polynomial with real algebraic coefficients, both verifiers and all synthesis steps are effective and terminate.
	\end{theorem}
	For general Transformer expressions with transcendental operations, an exact conclusion still requires an identity verifier, and when the solver fails or times out, the conclusion is \emph{unknown}, not infeasible. Section~\ref{sec:approx} provides a positive-margin alternative, while Appendix~\ref{app:exact} extends exact verification to fixed single-valued semialgebraic basic operations.

	\section{Structure and complexity of minimum closed states}\label{sec:hardness}
	By Theorem~\ref{thm:pair}, selecting the minimum closed state is a minimum-ones problem over the candidate library \citep{doi:10.1137/S0097539799349948}. The following results relate its complexity to the requirement of transition closure.
	
	\subsection{A sufficient condition for a least selector}\label{sec:least-selector}
	For each type $v$, let $\mathcal L_v=\{1,\ldots,N_v\}$, and let $\mathcal T_v$ contain every next-step semantic variable, candidate auxiliary variable, and response with source domain $X_v$. If a target $q\in\mathcal T_v$ is semantic or a response, it is \emph{mandatory}. Otherwise, it is \emph{optional} and has a destination candidate $\operatorname{cand}(q)=(w,k)$. Let the \emph{determining family} $\mathcal D_q$ contain all sets $I\subseteq \mathcal L_v$ such that retaining the candidates in $I$ suffices to determine $q$, that is, $q$ is constant on states mapped to the same value by $x\mapsto(s_v(x),(f_{v,j}(x))_{j\in I})$, and call $q$ supported if such a set exists. Any set in this family remains in it after adding indices, but several minimal sets can be incomparable. For example, a candidate and its cube carry the same information, so either one can suffice. If this family is nonempty and closed under intersection, the intersection $A_q=\bigcap_{I\in\mathcal D_q}I$ belongs to $\mathcal D_q$ and is its unique least set.
	
	\begin{theorem}[Least admissible selector]\label{thm:least-selector}
		Suppose every nonempty $\mathcal D_q$ is intersection-closed. An empty $\mathcal D_q$ for a mandatory target implies infeasibility. Otherwise, form a directed graph on the auxiliary coordinates $(v,j)$. For every supported optional target $q\in\mathcal T_v$, insert the edges $\operatorname{cand}(q)\to(v,j)$ for $j\in A_q$. Mark $\operatorname{cand}(q)$ forbidden for each unsupported optional target. Let $\mathcal B$ consist of the nodes $(v,j)$ with $j\in A_q$ for a mandatory target, and let $\mathcal R$ be the vertices reachable from $\mathcal B$, including $\mathcal B$ itself. An admissible selector exists exactly when $\mathcal R$ contains no forbidden vertex. In that case, $J_v=\{j:(v,j)\in\mathcal R\}$ is the unique least admissible selector and hence the unique minimum-cardinality selector.
	\end{theorem}
	The graph propagates the update requirements from retaining a variable, including those around cycles. Its selector also minimizes every cost that never decreases with more variables. This selector retains enough information, but the given templates may still fail to express its updates.
	
	\begin{proposition}[Recognizing the structural condition]\label{prop:recognize-support}
		\rev{With a sound, complete, terminating scalar fiber verifier, applying Algorithm~\ref{alg:recognize} in Appendix~\ref{app:least-selector} to every target decides the hypothesis of Theorem~\ref{thm:least-selector} with at most $\sum_v(N_v+2)|\mathcal T_v|$ scalar fiber-verifier calls. When the hypothesis holds, the returned supports $A_q$ define the graph of that theorem.}
	\end{proposition}
	This bound counts verifier calls. For finite tables, verification takes polynomial time. The condition is only sufficient, so failing it neither shows infeasibility nor rules out a least selector. It holds if, among states with equal semantic values, the candidates vary independently, so every combination of their values occurs. If the semantic and auxiliary variables are disjoint Boolean sets, and the domain contains all combinations, a least selector already follows from the deterministic case of \citet[Theorem~8]{dean1997model}. Our condition and its checking procedure apply to general functions. Appendix~\ref{app:least-selector} proves the all-combinations case and gives a nonlinear example with a cycle.
	
	\subsection{When transition closure requires a combinatorial choice}
	\begin{theorem}[A complexity boundary for transition closure]\label{thm:dynamic-hardness}
		\rev{\textup{(i)} For explicitly listed finite rational domains and evaluation tables, deciding whether an admissible selector of size at most $\bar k$ exists is NP-complete, even with one type, a constant response, one involutive transition (applying it twice returns every state to itself), mandatory state-pair conditions that force one designated auxiliary coordinate, and distinguishing sets of size at most two.}
		
		\rev{\textup{(ii)} For polynomially represented functions, minimum admissible selection is NP-hard for a linear involution on a full-dimensional rational box, with semantic and candidate functions of degree at most two.}
		
		\rev{\textup{(iii)} When every distinguishing set in the explicit state-pair clauses has size at most one, a least admissible selector, or infeasibility, is computable in time linear in the clause representation.}
	\end{theorem}
	Without updates, the construction behind part~(i) is easy, since replacing the transition with the identity makes the empty selector admissible. The difficulty does not come from complex formulas either, since each admissible selector has polynomial updates of degree at most two on the finite domain and on a compact union of segments. Computing the next semantic variables also leaves no choice, since it only requires one fixed auxiliary variable. However, updating this variable requires a vertex cover, while the reverse transition adds only implications back to it. Therefore, the difficulty comes from updating the retained auxiliary variables. Appendix~\ref{app:dynamic-hardness} provides the constructions and proofs.
	
	Theorem~\ref{thm:hardness} in Appendix~\ref{app:hardness} also shows NP-hardness for identity transitions with linear supplied functions, and NP-completeness in the rational affine case. It uses an Exact Cover by 3-Sets reduction, which isolates the static sparse-representation hardness \citep{natarajan1995sparse,jokar2008sparse}. Appendix~\ref{app:hardness} gives its proof. In contrast, Theorem~\ref{thm:dynamic-hardness} isolates the extra choices required to update the selected state. CLUE \citep{ovchinnikov2021clue} optimizes over linear extraction subspaces and allows nonlinear reduced dynamics. Our results target subsets of specified features and discrete transitions. Appendix~\ref{app:examples} further distinguishes executable nonlinear state closure from finite-dimensional linear invariant lifting.

	\section{Certified numerical discovery}\label{sec:approx}
	For most decoder applications, exact equality is too strict. A numerical procedure must control both the error of the proposed high-level program and the error generated when computing the synthesis constraints. Replacing exact equality with a sampled least-squares objective provides neither a uniform guarantee nor a termination argument. We use a positive verification margin, as in delta-decision methods \citep{kong2018delta}, and derive an explicit bound on the number of verification calls for templates affine in their parameters.
	
	Both the next values of the retained variables and the specified outputs have pre-defined allowable errors, and we also fix an additional margin $\delta>0$. Suppose that the $p_S$ coefficients of the template take values within $[-B_S,B_S]$. Assume that when each coefficient changes by at most 1, each value calculated by the program changes by at most $L_S$. Under the assumptions in Appendix~\ref{app:gap}, the loop for finding the coefficients using counterexamples terminates after at most $\lceil(1+8B_SL_S/\delta)^{p_S}\rceil$ verifications (Theorem~\ref{thm:gap}). At the end, it either returns a program or correctly reports that no coefficients in this range allow the error to stay within the allowable error. The returned program has an error over the entire state domain that is at most $\delta$ greater than the allowable error. Each verification can be done by checking a finite number of points covering the entire state domain. The number of points needed depends on how fast these errors can change as the state changes, which is given by a known function called the modulus of continuity. Appendix~\ref{app:execution} further adds constraints to ensure that the retained variables never exceed a given range (Corollary~\ref{cor:execution}), and then gives an upper bound on the error of the output after a finite number of steps (Proposition~\ref{prop:response}).

	\subsection{Using state pairs at a nonzero tolerance}
	The exact deletions of Algorithm~\ref{alg:selector} cannot be automatically carried over to approximate synthesis. A feature that cannot be predicted exactly may still be predicted within an acceptable tolerance. State pairs remain useful as long as their target separation is compared with the error tolerance accepted by the numerical procedure.
	
	\begin{proposition}[Quantitative state-pair certificate]\label{prop:mainpairerror}
		For a scalar target $f_{\rm tar}$, extractor $\alpha$, and proposed readout $\psi$, suppose $\alpha(x)=\alpha(x')$. Then every deterministic $\psi$ satisfies
		$
		\max\{|f_{\rm tar}(x)-\psi(\alpha(x))|,|f_{\rm tar}(x')-\psi(\alpha(x'))|\}
		\ge \tfrac12|f_{\rm tar}(x)-f_{\rm tar}(x')|.
		$
		If $\psi$ is $K_\psi$-Lipschitz, exact equality of the extracted states can be relaxed. The corresponding lower bound is $\tfrac12\max\{0,|f_{\rm tar}(x)-f_{\rm tar}(x')|-K_\psi\norm{\alpha(x)-\alpha(x')}_\infty\}$.
	\end{proposition}
	The full statement is in Appendix~\ref{app:fibers}.

	\section{Experiments}\label{sec:experiments}
	\paragraph{Experimental setup.}
	Acceptance and rejection rely on exact checks, with no floating-point residual threshold. Appendix~\ref{app:experiments} provides the detailed protocols for all six experiments.
	
	\paragraph{Experiment 1: exact discovery.}
	This experiment examines whether the deletion procedure of Theorem~\ref{thm:greatest} and the synthesis loop of Theorems~\ref{thm:exact} and~\ref{thm:minimum} yield correct answers. We used five small polynomial systems whose correct answers have been manually derived in Appendices~\ref{app:fibers}, \ref{app:exact}, and~\ref{app:examples}. Therefore, each output can be directly compared with the correct answer. The results were all consistent. Four systems had exact programs, and the fifth had none within its declared syntax and was rejected. All 12 tested templates stayed within the $p_S+1$ verifications of Theorem~\ref{thm:exact}, and each rejection certificate used at most three equations. Table~\ref{tab:exp1-main} lists the final templates.

	\paragraph{Experiment 2: verification cover size.}
	Theorem~\ref{thm:gap} bounds the number of verifications but not the cost of each one. This experiment calculates this cost when a single verification checks every point of the grid in Appendix~\ref{app:gap}. For a residual vector of width $d_{\rm res}$, a reference box of dimension $d_{\rm res}+1$, and a reference modulus $\omega_{\rm ref}(\eta)=\eta$, exact rational and integer calculations show that when $d_{\rm res}=4$, $\delta=10^{-2}$ and $10^{-3}$ require approximately $1.052\times10^{16}$ and $1.049\times10^{21}$ grid points, respectively. 
	
	\paragraph{Experiment 3: trained polynomial networks.}
	The systems in Experiment~1 used hand-constructed formulas, so the auxiliary variables to be retained could be derived manually. To test Theorems~\ref{thm:pair} through~\ref{thm:exact} on systems without such a derivation, we trained ten polynomial networks with six variables in each state in this experiment. These networks all had only two layers and used the square as the activation function, so each of their outputs was a polynomial of the input variables. Then, their weights were converted to rational numbers to make each check exact. Seven networks had exact programs. The other three each had a pair of states indicating missing information. These seven programs required a minimum of $1.00\pm1.00$ auxiliary variables, and all had degree two. To test Theorem~\ref{thm:exact}, we also solved all $122$ templates using direct coefficient matching, an independent method. Both methods yielded the same verdicts and coefficients, and the loop of Algorithm~\ref{alg:program} never exceeded $p_S+1$ verifications. We then applied Proposition~\ref{prop:response} to the trained floating-point networks. The one-step error of each program did not exceed $2.0\times10^{-4}$, and the error bound for six of the seven programs remained below $1.9\times10^{-4}$ regardless of the number of steps (Table~\ref{tab:exp3-cegis}).
	
	\paragraph{Experiment 4: auxiliary-update constraints.}
	The proof of Theorem~\ref{thm:dynamic-hardness} constructs a class of systems in which the smallest admissible selector contains $1+\tau(H)$ auxiliary variables. Here, $\tau(H)$ is the size of the minimum vertex cover of the graph $H$. This experiment tests this construction and the claim that its difficulty stems from updating the auxiliary variables. We generated $120$ such finite tables from graphs $H$ with $8,12,16,20,32,48$ vertices, edge probabilities $0.2$ and $0.5$, and ten seeds per configuration. A separate exact algorithm calculated $\tau(H)$. After solving the state-pair clauses, the minimum obtained for all $120$ systems was $1+\tau(H)$. Two controls removed the update requirement. The first control does not require the auxiliary variables to be updated, which is conventional feature selection. It retains only one auxiliary variable, whose next value cannot be calculated from the retained variables. The second control replaces the transition with the identity, in which case no auxiliary variable is needed. In both controls, the problem of choosing a vertex cover disappears.
	
	\paragraph{Experiment 5: alternative feature libraries.}
	This experiment tests two statements. According to Theorem~\ref{thm:pair}, rewriting the candidate variables (e.g., replacing $x$ with $x^3$) does not change which selectors are admissible. However, the given templates may no longer express the corresponding program. According to Theorem~\ref{thm:least-selector}, a structural condition that Proposition~\ref{prop:recognize-support} can check guarantees a least selector. We used the ten networks from Experiment~3 without retraining and changed only the library, so any differences come from the way the variables are written. The three libraries are the base library $\{x_i:1\le i\le4\}$ of state coordinates, the cubed library $\{x_i^3:1\le i\le4\}$, and their union. For the first statement, all three libraries give the same seven feasible networks and the same minimum numbers of auxiliary variables. However, with degree-two polynomial templates, all seven networks in the base library have exact programs, while only three in the cubed library do.
	
	For the second statement, Algorithm~\ref{alg:recognize} agrees with enumeration for all $50$ targets in the base library. The base and cubed libraries satisfy the structural condition, consistent with Proposition~\ref{prop:product-feature-images}. No network in the union library satisfies it for all targets. The networks with seeds $211,307,701,1009$ have respectively $4,4,2,4$ incomparable minimal admissible selectors there, and no least selector. The other three feasible networks also do not satisfy this condition. They still have a least selector, namely the empty selector. Therefore, this condition is sufficient but not necessary.
	
	\paragraph{\rev{Experiment 6: rejection certificates on pretrained decoders.}} This experiment tests Proposition~\ref{prop:mainpairerror} on two pretrained language models. This proposition requires only two states that are almost identical in the retained variables but differ in their outputs. These two states are taken from the model's actual execution. Therefore, the resulting error bound holds for the model itself, however a readout is fitted. We applied the readout construction from Appendix~\ref{app:normalizer} to the released GPT-2 small \citep{radford2019gpt2} and SmolLM2-1.7B \citep{benallal2025smollm2}, collecting their final residual states at $266{,}400$ and $284{,}160$ positions in the WikiText-2 test text \citep{merity2017wikitext}. The semantic value $s$ for eight token pairs (e.g., \emph{he} and \emph{she}) is the logit difference read before the final normalization, and the response is the logit difference output by the decoder. Their Pearson correlation is between $0.974$ and $0.989$. However, for each token pair in both decoders, there are two states certifying that any readout using only $s$ errs by at least $1.68$ logits on one of them. These certificates cover all readouts whose Lipschitz constant does not exceed $100$ times the largest slope of the decoder's own readout. Retaining the squared norm of Eq.~\eqref{eq:nativecandidate} completes the state, because the template of Eq.~\eqref{eq:nativetemplate} is then the closed form of the final normalization and unembedding. The residual norm changes the logit size through the final normalization, a mechanism already studied \citep{stolfo2024confidence}. Our certificates measure the error it causes on real states. The same test is applied to the last MLP layer, which produces the final residual state, where $s$ and the squared norm are retained from the input vector of that layer. With each variable in units of its own standard deviation, each token pair in both decoders has state pairs certifying that any update with slope at most $100$ errs by at least $0.74$ on $s$ and at least $4.59$ on the squared norm. Each token pair also has two states that differ by less than $0.01$ standard deviations in these two variables, but the decoder prefers different tokens on them. Therefore, the squared norm completes the state needed for the readout, but not for the transition before the readout. Tables~\ref{tab:exp6} and~\ref{tab:exp6mlp} list these certificates.

	\section{Conclusion}\label{sec:conclusion}

	The structural condition indicates when state selection reduces to dependency propagation, while the involutive construction shows how auxiliary updates lead to combinatorial choices. The synthesis procedures distinguish insufficient state from insufficient program syntax, providing finite certificates. Given certified domain invariance, accepted numerical programs run independently with finite-horizon error bounds on specified original outputs.

	\section*{Limitations}
	Our results are relative to the declared state domain, semantics, candidate library, and program syntax. They do not guarantee that every checkpoint or domain covering all natural language contexts has a compact high-level program. Exact verification can be costly, and minimum-cost searches can grow exponentially. Synthesis guarantees require fixed extraction mappings and affine dependencies on unknown coefficients. Applying this approach to Transformer models requires supported semantics, a certified extraction range, and verification of transition and readout expressions over the declared domain. Only acceptance requires the last two conditions. Rejection certificates are validated by evaluating the original system at their witness states, so they are applicable to pretrained decoders, up to rounding errors in these evaluations. Experiment~6 computes such certificates for GPT-2 and SmolLM2. Under the assumptions of the numerical results, softmax and other transcendental operations are covered, while finite-precision execution also requires rounding error bounds and valid domains for basic operations.
	
	\section*{Acknowledgments}
	Generative AI tools were used to aid and polish the writing of this paper, to support the retrieval and discovery of related work, to assist in checking and revising portions of the mathematical arguments and proofs, and to support the writing and verification of experimental code. All AI-assisted content was independently verified by the authors, and all references identified with AI assistance were checked against the original publications. The authors take full responsibility for the final content of this work.

	\bibliography{custom}

\begin{thebibliography}{34}
\providecommand{\natexlab}[1]{#1}

\bibitem[{Adolfi et~al.(2025)Adolfi, Vilas, and
  Wareham}]{adolfi2025computational}
Federico Adolfi, Martina~G. Vilas, and Todd Wareham. 2025.
\newblock \href {https://doi.org/10.48550/arXiv.2410.08025} {The computational
  complexity of circuit discovery for inner interpretability}.
\newblock In \emph{International Conference on Learning Representations}.

\bibitem[{Anonymous(2026)}]{anonymous2026completion}
Anonymous. 2026.
\newblock How much state does a decodable concept leave out?
\newblock Under review.

\bibitem[{Ben~Allal et~al.(2025)Ben~Allal, Lozhkov, Bakouch,
  Mart{\'\i}n~Bl{\'a}zquez, Penedo, Tunstall, Marafioti, Kydl{\'\i}{\v{c}}ek,
  Piqueres~Lajar{\'\i}n, Srivastav, Lochner, Fahlgren, Nguyen, Fourrier,
  Burtenshaw, Larcher, Zhao, Zakka, Morlon, Raffel, von Werra, and
  Wolf}]{benallal2025smollm2}
Loubna Ben~Allal, Anton Lozhkov, Elie Bakouch, Gabriel
  Mart{\'\i}n~Bl{\'a}zquez, Guilherme Penedo, Lewis Tunstall, Andr{\'e}s
  Marafioti, Hynek Kydl{\'\i}{\v{c}}ek, Agust{\'\i}n Piqueres~Lajar{\'\i}n,
  Vaibhav Srivastav, Joshua Lochner, Caleb Fahlgren, Xuan-Son Nguyen,
  Cl{\'e}mentine Fourrier, Ben Burtenshaw, Hugo Larcher, Haojun Zhao, Cyril
  Zakka, Mathieu Morlon, and 3 others. 2025.
\newblock \href {https://doi.org/10.48550/arXiv.2502.02737} {{SmolLM2}: When
  smol goes big -- data-centric training of a small language model}.
\newblock \emph{arXiv preprint arXiv:2502.02737}.

\bibitem[{Birnick et~al.(2020)Birnick, Bl{\"a}sius, Friedrich, Naumann,
  Papenbrock, and Schirneck}]{birnick2020hitting}
Johann Birnick, Thomas Bl{\"a}sius, Tobias Friedrich, Felix Naumann, Thorsten
  Papenbrock, and Martin Schirneck. 2020.
\newblock \href {https://doi.org/10.14778/3407790.3407824} {Hitting set
  enumeration with partial information for unique column combination
  discovery}.
\newblock \emph{Proc. VLDB Endow.}, 13(12):2270–2283.

\bibitem[{Brinkmann et~al.(2024)Brinkmann, Sheshadri, Levoso, Swoboda, and
  Bartelt}]{brinkmann2024mechanistic}
Jannik Brinkmann, Abhay Sheshadri, Victor Levoso, Paul Swoboda, and Christian
  Bartelt. 2024.
\newblock \href {https://doi.org/10.18653/v1/2024.findings-acl.242} {A
  mechanistic analysis of a transformer trained on a symbolic multi-step
  reasoning task}.
\newblock In \emph{Findings of the Association for Computational Linguistics:
  ACL 2024}, pages 4082--4102. Association for Computational Linguistics.

\bibitem[{Clarke et~al.(2000)Clarke, Grumberg, Jha, Lu, and
  Veith}]{10.1007/10722167_15}
Edmund Clarke, Orna Grumberg, Somesh Jha, Yuan Lu, and Helmut Veith. 2000.
\newblock \href {https://doi.org/10.1007/10722167_15} {Counterexample-guided
  abstraction refinement}.
\newblock In \emph{Computer Aided Verification}, pages 154--169, Berlin,
  Heidelberg. Springer Berlin Heidelberg.

\bibitem[{Dean and Givan(1997)}]{dean1997model}
Thomas Dean and Robert Givan. 1997.
\newblock \href {https://cdn.aaai.org/AAAI/1997/AAAI97-017.pdf} {Model
  minimization in {M}arkov decision processes}.
\newblock In \emph{AAAI/IAAI}, pages 106--111.

\bibitem[{Flanagan and Leino(2001)}]{flanagan2001houdini}
Cormac Flanagan and K.~Rustan~M. Leino. 2001.
\newblock \href {https://doi.org/10.1007/3-540-45251-6_29} {Houdini, an
  annotation assistant for {ESC/Java}}.
\newblock In \emph{FME 2001: Formal Methods for Increasing Software
  Productivity}, volume 2021 of \emph{Lecture Notes in Computer Science}, pages
  500--517. Springer.

\bibitem[{Geiger et~al.(2025)Geiger, Ibeling, Zur, Chaudhary, Chauhan, Huang,
  Arora, Wu, Goodman, Potts, and Icard}]{geiger2025causal}
Atticus Geiger, Duligur Ibeling, Amir Zur, Maheep Chaudhary, Sonakshi Chauhan,
  Jing Huang, Aryaman Arora, Zhengxuan Wu, Noah Goodman, Christopher Potts, and
  Thomas Icard. 2025.
\newblock \href {https://jmlr.org/papers/v26/23-0058.html} {Causal abstraction:
  A theoretical foundation for mechanistic interpretability}.
\newblock \emph{Journal of Machine Learning Research}, 26(83):1--64.

\bibitem[{Goldowsky-Dill et~al.(2025)Goldowsky-Dill, Chughtai, Heimersheim, and
  Hobbhahn}]{goldowskydill2025deception}
Nicholas Goldowsky-Dill, Bilal Chughtai, Stefan Heimersheim, and Marius
  Hobbhahn. 2025.
\newblock \href {https://proceedings.mlr.press/v267/goldowsky-dill25a.html}
  {Detecting strategic deception with linear probes}.
\newblock In \emph{Proceedings of the 42nd International Conference on Machine
  Learning}, volume 267 of \emph{Proceedings of Machine Learning Research},
  pages 19755--19786. PMLR.

\bibitem[{Gross et~al.(2024)Gross, Agrawal, Kwa, Ong, Yip, Gibson, Noubir, and
  Chan}]{gross2024compact}
Jason Gross, Rajashree Agrawal, Thomas Kwa, Euan Ong, Chun~Hei Yip, Alex
  Gibson, Soufiane Noubir, and Lawrence Chan. 2024.
\newblock \href {https://doi.org/10.52202/079017-2523} {Compact proofs of model
  performance via mechanistic interpretability}.
\newblock In \emph{Advances in Neural Information Processing Systems},
  volume~37.

\bibitem[{Hadad et~al.(2026)Hadad, Katz, and Bassan}]{hadad2026formal}
Itamar Hadad, Guy Katz, and Shahaf Bassan. 2026.
\newblock \href {https://doi.org/10.48550/arXiv.2602.16823} {Formal mechanistic
  interpretability: Automated circuit discovery with provable guarantees}.
\newblock In \emph{International Conference on Learning Representations}.

\bibitem[{Huang et~al.(2026)Huang, Bakalova, Bhattamishra, Merrill, and
  Hahn}]{huang2026discovering}
Xinting Huang, Aleksandra Bakalova, Satwik Bhattamishra, William Merrill, and
  Michael Hahn. 2026.
\newblock \href {https://doi.org/10.48550/arXiv.2602.08857} {Discovering
  interpretable algorithms by decompiling transformers to {RASP}}.
\newblock In \emph{Proceedings of the 43rd International Conference on Machine
  Learning}, volume 306 of \emph{Proceedings of Machine Learning Research}.

\bibitem[{Jha et~al.(2010)Jha, Gulwani, Seshia, and Tiwari}]{jha2010oracle}
Susmit Jha, Sumit Gulwani, Sanjit~A. Seshia, and Ashish Tiwari. 2010.
\newblock \href {https://doi.org/10.1145/1806799.1806833} {Oracle-guided
  component-based program synthesis}.
\newblock In \emph{Proceedings of the 32nd ACM/IEEE International Conference on
  Software Engineering}, pages 215--224. ACM.

\bibitem[{Jokar and Pfetsch(2008)}]{jokar2008sparse}
Sadegh Jokar and Marc~E. Pfetsch. 2008.
\newblock \href {https://doi.org/10.1137/070686676} {Exact and approximate
  sparse solutions of underdetermined linear equations}.
\newblock \emph{SIAM Journal on Scientific Computing}, 31(1):23--44.

\bibitem[{Karp(1972)}]{Karp1972}
Richard~M. Karp. 1972.
\newblock \href {https://doi.org/10.1007/978-1-4684-2001-2_9}
  {\emph{Reducibility among Combinatorial Problems}}, pages 85--103.
\newblock Springer US, Boston, MA.

\bibitem[{Khanna et~al.(2001)Khanna, Sudan, Trevisan, and
  Williamson}]{doi:10.1137/S0097539799349948}
Sanjeev Khanna, Madhu Sudan, Luca Trevisan, and David~P. Williamson. 2001.
\newblock \href {https://doi.org/10.1137/S0097539799349948} {The
  approximability of constraint satisfaction problems}.
\newblock \emph{SIAM Journal on Computing}, 30(6):1863--1920.

\bibitem[{Kong et~al.(2018)Kong, Solar-Lezama, and Gao}]{kong2018delta}
Soonho Kong, Armando Solar-Lezama, and Sicun Gao. 2018.
\newblock \href {https://doi.org/10.1007/978-3-319-96142-2_15} {Delta-decision
  procedures for exists-forall problems over the reals}.
\newblock In \emph{Computer Aided Verification}, volume 10982 of \emph{Lecture
  Notes in Computer Science}, pages 219--235. Springer.

\bibitem[{Li et~al.(2023)Li, Patel, Vi{\'e}gas, Pfister, and
  Wattenberg}]{li2023inference}
Kenneth Li, Oam Patel, Fernanda Vi{\'e}gas, Hanspeter Pfister, and Martin
  Wattenberg. 2023.
\newblock \href
  {https://proceedings.neurips.cc/paper_files/paper/2023/hash/81b8390039b7302c909cb769f8b6cd93-Abstract.html}
  {Inference-time intervention: Eliciting truthful answers from a language
  model}.
\newblock In \emph{Advances in Neural Information Processing Systems},
  volume~36, pages 41451--41530.

\bibitem[{Lucchesi and Osborn(1978)}]{lucchesi1978candidate}
Cl{\'a}udio~L. Lucchesi and Sylvia~L. Osborn. 1978.
\newblock \href {https://doi.org/10.1016/0022-0000(78)90009-0} {Candidate keys
  for relations}.
\newblock \emph{Journal of Computer and System Sciences}, 17(2):270--279.

\bibitem[{Massidda et~al.(2026)Massidda, Bacciu, and
  Magliacane}]{massidda2026learning}
Riccardo Massidda, Davide Bacciu, and Sara Magliacane. 2026.
\newblock \href {https://doi.org/10.48550/arXiv.2611.37190} {Learning
  sufficient extensions of linear causal abstractions}.
\newblock \emph{arXiv preprint arXiv:2611.37190}.

\bibitem[{Merity et~al.(2017)Merity, Xiong, Bradbury, and
  Socher}]{merity2017wikitext}
Stephen Merity, Caiming Xiong, James Bradbury, and Richard Socher. 2017.
\newblock \href {https://openreview.net/forum?id=Byj72udxe} {Pointer sentinel
  mixture models}.
\newblock In \emph{International Conference on Learning Representations}.

\bibitem[{Natarajan(1995)}]{natarajan1995sparse}
B.~K. Natarajan. 1995.
\newblock \href {https://doi.org/10.1137/S0097539792240406} {Sparse approximate
  solutions to linear systems}.
\newblock \emph{SIAM Journal on Computing}, 24(2):227--234.

\bibitem[{Ovchinnikov et~al.(2021)Ovchinnikov, P{\'e}rez~Verona, Pogudin, and
  Tribastone}]{ovchinnikov2021clue}
Alexey Ovchinnikov, Isabel P{\'e}rez~Verona, Gleb Pogudin, and Mirco
  Tribastone. 2021.
\newblock \href {https://doi.org/10.1093/bioinformatics/btab010} {{CLUE}: Exact
  maximal reduction of kinetic models by constrained lumping of differential
  equations}.
\newblock \emph{Bioinformatics}, 37(12):1732--1738.

\bibitem[{Paige and Tarjan(1987)}]{paige1987three}
Robert Paige and Robert~E. Tarjan. 1987.
\newblock \href {https://doi.org/10.1137/0216062} {Three partition refinement
  algorithms}.
\newblock \emph{SIAM Journal on Computing}, 16(6):973--989.

\bibitem[{Radford et~al.(2019)Radford, Wu, Child, Luan, Amodei, and
  Sutskever}]{radford2019gpt2}
Alec Radford, Jeffrey Wu, Rewon Child, David Luan, Dario Amodei, and Ilya
  Sutskever. 2019.
\newblock \href
  {https://cdn.openai.com/better-language-models/language_models_are_unsupervised_multitask_learners.pdf}
  {Language models are unsupervised multitask learners}.
\newblock Technical report, OpenAI.

\bibitem[{Ravanbakhsh and
  Sankaranarayanan(2015)}]{ravanbakhsh2015counterexample}
Hadi Ravanbakhsh and Sriram Sankaranarayanan. 2015.
\newblock \href {https://doi.org/10.48550/arXiv.1505.01180} {Counterexample
  guided synthesis of switched controllers for reach-while-stay properties}.
\newblock \emph{arXiv preprint arXiv:1505.01180}.

\bibitem[{Ravichander et~al.(2021)Ravichander, Belinkov, and
  Hovy}]{ravichander2021probing}
Abhilasha Ravichander, Yonatan Belinkov, and Eduard Hovy. 2021.
\newblock \href {https://doi.org/10.18653/v1/2021.eacl-main.295} {Probing the
  probing paradigm: Does probing accuracy entail task relevance?}
\newblock In \emph{Proceedings of the 16th Conference of the {E}uropean Chapter
  of the {A}ssociation for {C}omputational {L}inguistics: Main Volume}, pages
  3363--3377, Online. Association for Computational Linguistics.

\bibitem[{Sharma et~al.(2013)Sharma, Gupta, Hariharan, Aiken, Liang, and
  Nori}]{sharma2013data}
Rahul Sharma, Saurabh Gupta, Bharath Hariharan, Alex Aiken, Percy Liang, and
  Aditya~V. Nori. 2013.
\newblock \href {https://doi.org/10.1007/978-3-642-37036-6_31} {A data driven
  approach for algebraic loop invariants}.
\newblock In \emph{Programming Languages and Systems (ESOP 2013)}, volume 7792
  of \emph{Lecture Notes in Computer Science}. Springer.

\bibitem[{Stolfo et~al.(2024)Stolfo, Wu, Gurnee, Belinkov, Song, Sachan, and
  Nanda}]{stolfo2024confidence}
Alessandro Stolfo, Ben Wu, Wes Gurnee, Yonatan Belinkov, Xingyi Song, Mrinmaya
  Sachan, and Neel Nanda. 2024.
\newblock \href {https://doi.org/10.52202/079017-3970} {Confidence regulation
  neurons in language models}.
\newblock In \emph{Advances in Neural Information Processing Systems},
  volume~37.

\bibitem[{Sutter et~al.(2025)Sutter, Minder, Hofmann, and
  Pimentel}]{sutter2025nonlinear}
Denis Sutter, Julian Minder, Thomas Hofmann, and Tiago Pimentel. 2025.
\newblock \href
  {https://proceedings.neurips.cc/paper_files/paper/2025/hash/dbb98528c9870377f3f0d133aae6050b-Abstract-Conference.html}
  {The non-linear representation dilemma: Is causal abstraction enough for
  mechanistic interpretability?}
\newblock In \emph{Advances in Neural Information Processing Systems},
  volume~38.

\bibitem[{Vafa et~al.(2024)Vafa, Chen, Rambachan, Kleinberg, and
  Mullainathan}]{vafa2024evaluating}
Keyon Vafa, Justin~Y. Chen, Ashesh Rambachan, Jon Kleinberg, and Sendhil
  Mullainathan. 2024.
\newblock \href {https://doi.org/10.52202/079017-0846} {Evaluating the world
  model implicit in a generative model}.
\newblock In \emph{Advances in Neural Information Processing Systems},
  volume~37.

\bibitem[{Weiss et~al.(2018)Weiss, Goldberg, and Yahav}]{weiss2018extracting}
Gail Weiss, Yoav Goldberg, and Eran Yahav. 2018.
\newblock \href {http://proceedings.mlr.press/v80/weiss18a/weiss18a.pdf}
  {Extracting automata from recurrent neural networks using queries and
  counterexamples}.
\newblock In \emph{Proceedings of the 35th International Conference on Machine
  Learning}, volume~80 of \emph{Proceedings of Machine Learning Research}.

\bibitem[{Zhu et~al.(2026)Zhu, {Garrido Mejia}, and
  Janzing}]{zhu2026constructive}
Yuchen Zhu, Sergio~Hernan {Garrido Mejia}, and Dominik Janzing. 2026.
\newblock \href {https://doi.org/10.48550/arXiv.2611.31795} {Constructive
  causal abstraction and a case study in mechanistic interpretability}.
\newblock \emph{arXiv preprint arXiv:2611.31795}.

\end{thebibliography}
	
	\appendix
	
	\section{Operational specification and notation}\label{app:specification}
	The low-level system is fixed before discovery. Each edge has a fixed source and destination type, and its input domain contains every state involved in the claimed guarantee. A source state need not be prompt-reachable, but this choice must be explicit. Conversely, a guarantee limited to finitely many prompt states is not a statement about an open activation neighborhood. The exact selector results and their finite synthesis bounds do not require differentiability. The numerical implementation uses separately stated effective compact-domain assumptions.
	
	An original Transformer can be represented by its full residual and cache state between computational components. Alternatively, the original transition on edge $e$ can be denoted by $F^{\rm orig}_e$. Suppose a supplied extraction map $\Phi_v$ from original states satisfies $\Phi_{\dst(e)}\circ F^{\rm orig}_e=F_e\circ\Phi_{\src(e)}$ and preserves the selected responses. Then an accepted program composed with $\Phi_v$ gives a high-level program for the original model. This composition follows by substitution. The forward synthesis identities do not require readout injectivity.
	
	A discovery instance uses only finitely many types and edges. For bounded generation, token positions, remaining horizon, and cache sizes can be retained in the type, while the controlled execution is finitely unfolded. The present results apply only to the declared finite family of transitions.
	
	The extraction library is finite as syntax. Each primitive specifies its arguments and arithmetic cost. Permitted primitives can include fixed residual projections, predefined cache statistics, squared norms, and normalization expressions with certified denominators. Evaluating an edge for an offline target is allowed, but treating the edge itself as a primitive of the \emph{online} extraction program is not. The same distinction applies to remaining-decoder calls.
	\subsection{Notation}
	\begin{table*}[t]
		\centering
		\small
		\begin{tabular}{@{}ll@{}}
			\toprule
			Symbol & Meaning\\
			\midrule
			$\Types,\Edges,\Outputs$ & Types, fixed transitions, and response types.\\
			$X_v,n_v,F_e$ & Low-level domain, ambient dimension, and transition.\\
			$s_v,m_v,r_v$ & Supplied semantics, their coordinate count, and response.\\
			$f_{v,j},N_v,N$ & Optional expressions, per-type count, and total count.\\
			$J_v,\alpha^J_v,d_v$ & Selected indices, extractor, and stored dimension.\\
			$b_{v,j},\Delta_v$ & Boolean selection variable and distinguishing-index set.\\
			$\mathcal T_v,\mathcal D_q,A_q$ & Scalar targets, determining sets, and their intersection.\\
			$\mathcal B,\mathcal R$ & Required auxiliary nodes and their dependency closure.\\
			$S,\Syntax,c(S)$ & Program template, finite template family, and cost.\\
			$\theta,p_S$ & Joint unknown coefficient vector and its dimension.\\
			$g^S_e,o^S_v$ & Explicit high-level update and response formulas.\\
			$R_a,u_a,y_a,D_a$ & Exact residual, coefficient row, target, and test domain.\\
			$\Samples,M_{\Samples},y_{\Samples}$ & Learned tests and their finite linear system.\\
			$\lambda$ & Left-nullspace certificate for an inconsistent system.\\
			$h_\nu,\phi_\nu,\beta_\nu,\Omega_\nu$ & Numerical inequality, its affine data, and domain.\\
			$\Theta_S,B_S,L_S$ & Coefficient cube, its radius, and coefficient sensitivity bound.\\
			$\delta,\varepsilon_e,\varepsilon_v^{\rm out}$ & Verification margin and error tolerances before relaxation.\\
			$Z_v,\underline z_v,\overline z_v$ & High-level box and its coordinate endpoints.\\
			$Q_t,\Lambda_t,T$ & High-level suffix response, its sensitivity, and path length.\\
			$\eta_0$ & Initialization discrepancy.\\
			\bottomrule
		\end{tabular}
		\caption{Notation.}
		\label{tab:notation}
	\end{table*}
	Table~\ref{tab:notation} lists the notation. All semantic coordinate maps remain fixed when a selector or coefficient vector changes. \rev{Auxiliary coordinates receive no semantic names, even when closure requires them.}
	
	\section{State-pair certificates and greatest-selector discovery}\label{app:fibers}
	\begin{algorithm}[!htbp]
		\caption{Greatest admissible selection from a fixed library}\label{alg:selector}
		\begin{algorithmic}[1]
			\Require The semantic maps, candidate functions, transitions, responses, and an exact fiber verifier.
			\State $J_v\gets\{1,\ldots,N_v\}$ for each $v\in\Types$.
			\Loop
			\State Verify all successor and response fiber conditions for $\alpha^J$.
			\If{all conditions hold}
			\State \Return $J$ and the verified fiber conditions.
			\EndIf
			\State Receive a source pair $(x,x')$ and a differing required target.
			\If{the target is a semantic coordinate or a response}
			\State \Return infeasible, with the witness and previous deletion record.
			\EndIf
			\State Let $f_{w,k}$ be the optional successor coordinate named by the witness.
			\State Record the witness and set $J_w\gets J_w\setminus\{k\}$.
			\EndLoop
		\end{algorithmic}
	\end{algorithm}
	\subsection{A factorization lemma}
	\begin{lemma}\label{lem:factor}
		Let $\alpha:X\to \mathcal Z$ and $f_{\rm tar}:X\to \mathcal Y$ be arbitrary maps. There is a map $\psi:\alpha(X)\to \mathcal Y$ with $f_{\rm tar}=\psi\circ \alpha$ if and only if $\alpha(x)=\alpha(x')$ implies $f_{\rm tar}(x)=f_{\rm tar}(x')$. When it exists, $\psi$ is unique on $\alpha(X)$.
	\end{lemma}
	\begin{proof}
		Necessity follows by applying $\psi$ to equal values of $\alpha$. Conversely, for any $z\in \alpha(X)$, define $\psi(z)$ as the common value of $f_{\rm tar}$ on the nonempty set $\{x\in X:\alpha(x)=z\}$. The implication makes this value independent of the representative. Any map satisfying $f_{\rm tar}=\psi\circ \alpha$ must therefore take this value at $z$, which proves uniqueness.
	\end{proof}
	The lemma is set-theoretic and imposes no smoothness or executable-expression guarantee.
	
	\subsection{Proof of Theorem~\ref{thm:pair}}
	\begin{proof}
		First suppose that $J$ is admissible. Take $x,x'\in X_v$ such that $s_v(x)=s_v(x')$. If all selected optional source coordinates also agree, then $\alpha^J_v(x)=\alpha^J_v(x')$. Def.~\ref{def:admissible} forces equality of every required successor coordinate and of the response when present. Consequently, a difference in a successor semantic coordinate or in the response requires that some member of $\Delta_v(x,x')$ be selected. This is $\bigvee_{j\in\Delta_v(x,x')} b_{v,j}$. A difference in optional successor coordinate $k$ has the same consequence whenever $k$ is selected at the destination, $\neg b_{w,k}\ \lor\ \bigvee_{j\in\Delta_v(x,x')} b_{v,j}$.
		
		Conversely, suppose every clause holds. For two states with equal extracted source state, their current semantics agree and no selected index belongs to $\Delta_v(x,x')$. A difference in a successor semantic coordinate would violate $\bigvee_{j\in\Delta_v(x,x')} b_{v,j}$. A difference in a selected optional successor coordinate would violate $\neg b_{w,k}\ \lor\ \bigvee_{j\in\Delta_v(x,x')} b_{v,j}$. At a response type, a response difference would also violate $\bigvee_{j\in\Delta_v(x,x')} b_{v,j}$. Lemma~\ref{lem:factor} therefore supplies each map in Def.~\ref{def:admissible} on the attained image.
		
		Now let $J$ and $J'$ be admissible and form their componentwise union $J''$. Equality of $\alpha^{J''}_v$ implies equality of both $\alpha^J_v$ and $\alpha^{J'}_v$. Their separate closure identities imply equality of every successor coordinate selected by $J''$. Responses are preserved by either representation. Thus $J''$ is admissible. There are at most $2^N$ selectors. If at least one is admissible, taking the finite union of all of them gives an admissible selector containing every other one, and it is uniquely greatest.
	\end{proof}

	\subsection{Proof of Theorem~\ref{thm:greatest}}
	\begin{proof}
		Write $J^{(0)}$ for the full library and $J^{(i)}$ for the current selector after $i$ deletions. We maintain the invariant that every admissible selector $J'$ satisfies $J'_v\subseteq J^{(i)}_v$ at every type. The invariant holds initially.
		
		Suppose the verifier produces an edge $e:v\to w$, two source states with the same extracted value under $\alpha^{J^{(i)}}_v$, and an optional successor coordinate $f_{w,k}$ with $k\in J^{(i)}_w$ whose values differ at the two successor states. Since $J'_v\subseteq J^{(i)}_v$, equality under the current extractor also implies equality under $\alpha^{J'}_v$ for every admissible selector $J'$. If such a $J'$ contained $k$ at $w$, the admissibility condition Def.~\ref{def:admissible} would force $f_{w,k}$ to have the same value at the two successor states, contradicting the witness. Therefore every admissible $J'$ omits $k$, and deleting it preserves the invariant.
		
		If the witness instead gives a difference in a successor semantic coordinate or response, the same argument contradicts admissibility of every selector satisfying the invariant. Reporting nonexistence is therefore sound. If the verifier finds no violation, Lemma~\ref{lem:factor} establishes admissibility of the current selector. The invariant then proves that it is greatest. Each nonterminal call deletes one previously present optional index, so there are at most $N$ such calls and one final accepting or rejecting call.
	\end{proof}
	Witnesses obtained for a common current selector each exclude their named coordinate from every admissible selector, so their deletions can also be applied as a batch. Deleting one or several coordinates can cause another retained coordinate to violate the admissibility conditions. The verifier must therefore recheck all remaining successor and response conditions, including those on incoming edges of affected types. Checking only the edge that produced the most recent witness would be insufficient. The algorithmic bound assumes each verifier call checks all current requirements, or that an equivalent implementation maintains and eventually processes all pending checks.
	
	\subsection{Why adding a feature can destroy closure}
	For example, with $F(x_0,x_1,x_2)=(x_0,x_2,x_2)$, $s(x_0,x_1,x_2)=r(x_0,x_1,x_2)=x_0$, and candidate $f_1=x_1$, the empty selector is admissible whereas retaining $x_1$ is not: $(0,0,0)$ and $(0,0,1)$ have identical extracted states but different successor $x_1$ values.
	
	Intersection closure also fails. On $[-1,1]^2$, take the identity transition, semantic map $s(x_0,x_1)=x_0$, response $r(x_0,x_1)=x_1$, and optional features $x_1$ and $x_1^3$. Either singleton selector is admissible with unrestricted deterministic readouts, but their empty intersection is not. Their union is admissible, as Theorem~\ref{thm:pair} requires. 
	
	\subsection{Quantitative use of a pair witness}
	\paragraph{Full statement and proof of Proposition~\ref{prop:mainpairerror}.}
	Let a scalar target $f_{\rm tar}:X\to\R$ be approximated by $\psi\circ \alpha$. If $\alpha(x)=\alpha(x')$, then
	\begin{equation}\label{eq:pairerror}
		\begin{split}
			\max\{&|f_{\rm tar}(x)-\psi(\alpha(x))|,\\
			&|f_{\rm tar}(x')-\psi(\alpha(x'))|\}\\
			&\ge \tfrac12|f_{\rm tar}(x)-f_{\rm tar}(x')|.
		\end{split}
	\end{equation}
	If $\psi$ is $K_\psi$-Lipschitz and the two extracted states need not agree, the right-hand side can instead be replaced by
	\begin{equation}\label{eq:nearerror}
		\begin{split}
			\tfrac12\max\{0,\,&|f_{\rm tar}(x)-f_{\rm tar}(x')|\\
			&-K_\psi\norm{\alpha(x)-\alpha(x')}_\infty\}.
		\end{split}
	\end{equation}
	\begin{proof}
		Insert and subtract $\psi(\alpha(x))$ and $\psi(\alpha(x'))$ in the target difference and use the triangle inequality. With equal extracted states the middle term is zero. Otherwise the Lipschitz assumption bounds it by $K_\psi\norm{\alpha(x)-\alpha(x')}_\infty$. Each remaining term is at most their maximum, which proves both inequalities.
	\end{proof}

	\section{Exact coefficient synthesis and certificates}\label{app:exact}
	\begin{algorithm}[!htbp]
		\caption{Exact program discovery in a finite syntax}\label{alg:program}
		\begin{algorithmic}[1]
			\Require Cost-ordered templates and a terminating exact identity verifier.
			\For{each template $S$ not excluded by certified selector constraints}
			\State Initialize the finite constraint set $\Samples\gets\varnothing$.
			\Loop
			\State Solve $M_{\Samples}\theta=y_{\Samples}$ exactly.
			\If{the system is inconsistent}
			\State Store a certificate as in Theorem~\ref{thm:exact} and terminate the current inner loop.
			\EndIf
			\State Let $\theta$ be a solution and verify every identity in \eqref{eq:linearidentity}.
			\If{all identities hold}
			\State \Return the instantiated template and its identity certificate.
			\EndIf
			\State Receive $(a,x)$ with $R_a(x;\theta)\ne0$.
			\State Append $u_a(x)^\trans\theta=y_a(x)$ to $\Samples$.
			\EndLoop
			\EndFor
			\State \Return infeasible within the declared syntax, with all rejection records.
		\end{algorithmic}
	\end{algorithm}
	\subsection{Constructing the affine residual system}
	A scalar coordinate of a template has a fixed expression of the form
	\begin{equation}\label{eq:templateform}
		g^S_{e,j}(z;\theta)=\gamma^S_{e,j,0}(z)+
		\sum_{i=1}^{p_S}\theta_i\gamma^S_{e,j,i}(z),
	\end{equation}
	where the $\gamma$ functions are known. A zero function indicates that the corresponding coefficient is unused in that scalar expression, while coefficient sharing is represented by the same $\theta_i$ appearing in multiple expressions. Terminal response templates have the same form. Substitution of the fixed extractor into \eqref{eq:templateform} produces the coefficient row $u_a(x)$\rev{. The} successor target minus the fixed term gives $y_a(x)$. The expression may be nonlinear in the state and may contain multiple nonlinear operations while the residual remains affine in $\theta$.
	
	Only one-step identities must be affine in $\theta$\rev{. Correctness} of their compositions follows from the separately verified identities.
	
	\subsection{Proof of Theorem~\ref{thm:exact}}
	\begin{proof}
		Let $\operatorname{Sol}(\Samples)=\{\theta:M_{\Samples}\theta=y_{\Samples}\}$. Whenever this affine set is nonempty, the proposed vector belongs to it. Suppose the identity verifier returns the equation $u_a(x)^\trans\theta=y_a(x)$ violated by that proposal. The equation is not true on all of $\operatorname{Sol}(\Samples)$. Its intersection with $\operatorname{Sol}(\Samples)$ is therefore either empty or an affine set of strictly smaller dimension. There can be at most $p_S$ strict dimension decreases while the solution set remains nonempty. At dimension zero, the next call either verifies the unique remaining proposal or returns an equation making the system inconsistent. Thus at most $p_S+1$ verification calls occur.
		
		If a coefficient vector satisfying all identities in \eqref{eq:linearidentity} exists, it satisfies every returned equation, so the finite linear system can never be inconsistent. Termination therefore ends in successful verification. Conversely, a verified vector satisfies all required functional identities by the verifier specification. An inconsistent finite subsystem cannot be satisfied by any globally valid coefficient vector, so rejection is sound.
		
		For the certificate size, an inconsistent system in $p_S$ unknowns has an augmented matrix whose rank exceeds the coefficient rank. Select a basis of at most $p_S$ coefficient rows. At least one further augmented row fails the corresponding affine consistency relation. These at most $p_S+1$ rows are inconsistent. Equivalently, the right-hand side lies outside the column space of the coefficient matrix, so there is a left-null vector $\lambda$ whose inner product with the right-hand side is nonzero. This is exactly 	$
		\lambda^\trans M_{\Samples}=0,
		\; \lambda^\trans y_{\Samples}\ne0.
		$
		Exact elimination can produce such a vector. For $p_S=0$, the sole coefficient vector is the empty tuple. One verification call either accepts it or returns a scalar equation $0=y_a(x)\ne0$, which is already a rejection certificate.
	\end{proof}
	A vector witness may add several independent equations at once and can only reduce the number of verification calls. Acceptance certifies the returned coefficient vector, not every vector remaining in the accumulated affine solution set.
	
	\subsection{Proof of Theorem~\ref{thm:minimum}}
	\begin{proof}
		By Theorems~\ref{thm:pair} and \ref{thm:greatest}, every preprocessing deletion and every stored pair clause is valid for all admissible selectors. Any exact executable template is admissible, so preprocessing cannot remove a feasible exact program. The inner loop decides each unpruned template under its stated verifier assumptions. Since $\Syntax$ is finite, the outer loop terminates. If it accepts a template, every strictly cheaper template has already been ruled out by a valid rejection certificate or excluded by a sound selector constraint. The returned cost is therefore minimal. If no template is accepted, every member has a certificate ruling it out. Summing the per-template verification bounds gives the displayed total bound.
		
		For the effective specialization, every violation of a fiber identity is an existential semialgebraic condition in two source states. For example, for an edge $e:v\to w$ and a chosen successor coordinate $j$, it has the form
		\begin{equation}\label{eq:fiberquery}
			\begin{gathered}
				x,x'\in X_v,\;
				\alpha^J_v(x)=\alpha^J_v(x'),\\
				[\alpha^J_w(F_e(x))]_j\ne[\alpha^J_w(F_e(x'))]_j.
			\end{gathered}
		\end{equation}
		The response case is analogous. There are finitely many such coordinate tests. Real quantifier elimination decides emptiness and provides real algebraic points when a counterexample exists.
		
		Coefficient synthesis can be initialized with any algebraic vector, such as zero. Given algebraic counterexamples, all entries of the accumulated finite linear system are algebraic. Gaussian elimination over the real algebraic numbers decides consistency and returns an algebraic solution whenever the system is consistent over $\R$. For such a proposed vector, the set $\{x\in D_a:R_a(x;\theta)\ne0\}$ is semialgebraic over the real algebraic numbers. Its emptiness and an algebraic witness are again decidable. By induction, every counterexample, coefficient-system entry, and proposed coefficient vector remains real algebraic. The termination bound therefore gives an effective decision procedure even when a real solution to the universal system exists but is not given in advance.
	\end{proof}

	\subsection{Semialgebraic primitives and checkable rejection}
	Polynomial syntax is sufficient for the effective theorem but not necessary. A fixed primitive may instead be given by a semialgebraic graph with a unique real output on its declared input domain, described with real algebraic constants. A positive square root, for example, can be represented by a quadratic equation together with a nonnegativity condition. Such a primitive is a fixed operation, not an unknown function.
	
	\begin{corollary}[Exact synthesis with semialgebraic primitives]\label{cor:semialgebraic}
		The effective conclusion of Theorem~\ref{thm:minimum} remains valid when the transitions, supplied functions, and templates have single-valued semialgebraic graphs over the real algebraic numbers, provided the dependence of the templates on the unknown coefficients remains affine. Domain and branch conditions are included in each verification query.
	\end{corollary}
	The proof introduces variables for the intermediate primitive values and applies quantifier elimination to the graph constraints. At algebraic source points, these intermediate values are algebraic, so the resulting finite coefficient systems remain effective. The extension covers the positive normalization denominator of Appendix~\ref{sec:normalizer}. It does not cover a general exponential primitive.

	\subsection{Proof of Corollary~\ref{cor:semialgebraic}}
	\begin{proof}
		For each primitive in the fixed expression graph, let a real variable represent its output, with its inputs and output constrained by the corresponding semialgebraic graph. Composition is represented by conjunction and existential quantification over these intermediate variables. Because each graph is single-valued on the declared domain, the resulting constraints describe the corresponding function with the specified branch. They therefore do not admit an alternative value for a square root or any other primitive. Thus, when the proposed coefficient vector is algebraic, every fiber violation and every single-state identity violation is a semialgebraic condition over the real algebraic numbers.
		
		Real quantifier elimination decides these conditions and produces algebraic source witnesses when they are satisfiable. Evaluating a single-valued semialgebraic function at algebraic arguments gives algebraic outputs. Its graph fiber is a singleton semialgebraic set over the real algebraic numbers. Such a nonempty semialgebraic set contains an algebraic point, which in this case must be the unique output. Consequently all coefficient rows and target values at returned points are algebraic. Exact elimination therefore yields algebraic coefficient vectors for subsequent verification. The rank-decrease proof of Theorem~\ref{thm:exact} is unchanged because affine dependence on the coefficients is retained. The finite outer search and its cost proof then apply without modification.
	\end{proof}
	A primitive with several graph branches is allowed only after the intended branch has been specified so that the function is single-valued. A graph describing both signs of a square root would not satisfy the premise. Real algebraic constants can be represented effectively, for example by a defining integer polynomial together with an isolating interval. The corollary \rev{covers only such effectively represented constants}.
	
	\subsection{An explicit formula-level rejection certificate}
	The following example gives an explicit formula-level rejection certificate. On $[-1,1]$ let the semantic state be $s(x)=x^3$ and the response $r(x)=x$. There is no state-pair obstruction because $s$ is injective, but no affine readout $o(z;\theta)=\theta_1+\theta_2z$ can represent the response exactly. Evaluations at $x=0,1,1/2$ impose
	$
	\theta_1=0,\; \theta_1+\theta_2=1,\;
	\theta_1+\theta_2/8=1/2,
	$
	and multiplying by $-7,-1,8$ and summing gives $0=3$. The certificate rejects \rev{only} the affine readout. A cube-root primitive would express the response exactly. Every equation in the certificate is obtained by exact evaluation of the target relation, so the contradiction does not depend on an optimizer. Appendix~\ref{app:examples} gives the full polynomial-language obstruction.
	
	\subsection{A finite verifier for polynomial box domains}
	The general semialgebraic result is deliberately broader than necessary in the full-dimensional polynomial case. The following elementary specialization gives an explicit identity verifier without an abstract equality oracle.
	\begin{proposition}\label{prop:grid}
		Suppose a scalar residual is polynomial in $n$ source coordinates, with degree at most $d_{\rm deg}$ in each coordinate, on a box with nonempty interior. Choose $d_{\rm deg}+1$ distinct rational nodes in the interior of each coordinate interval. The residual vanishes on the box if and only if it vanishes on the Cartesian product of these node sets.
	\end{proposition}
	\begin{proof}
		A univariate polynomial of degree at most $d_{\rm deg}$ that vanishes at $d_{\rm deg}+1$ distinct points is zero. Apply this fact to the first variable with all other variables fixed at their grid nodes. Every coefficient polynomial in the remaining variables vanishes at the remaining tensor grid. Induction over the number of variables shows that all coefficients vanish. The converse is immediate.
	\end{proof}
	Thus one can compute a degree bound from the known expression, evaluate the finite grid exactly, and return the first nonzero value as a counterexample. This can require $(d_{\rm deg}+1)^n$ evaluations. Symbolic coefficient comparison often avoids the tensor grid. Both approaches establish a functional identity within a degree-bounded polynomial class, unlike unrestricted finite testing of analytic functions.
	
	\subsection{Certificates and incomplete solvers}
	A successful exact output records the selected program and its functional-identity evidence, while rejection records an applicable state-pair certificate or a finite inconsistent coefficient subsystem. A timeout or uncertified floating-point inconsistency cannot establish infeasibility or minimum cost.
	
	\section{Least admissible selectors and their structural condition}\label{app:least-selector}
	We regard auxiliary coordinates as the finite set
	$
	\mathcal I=\{(v,j):v\in\Types,\ j\in \mathcal L_v\}
	$
	and identify a selector $J$ with
	$
	\widehat J=\{(v,j):j\in J_v\}\subseteq\mathcal I.
	$
	The finite target list $\mathcal T_v$ contains one occurrence of every scalar coordinate of $s_w\circ F_e$ and $f_{w,k}\circ F_e$ for each outgoing edge $e:v\to w$, together with $r_v$ if $v\in\Outputs$. Occurrences may be kept separately even when their functions coincide. For an optional occurrence $q=f_{w,k}\circ F_e$, the destination coordinate is $\operatorname{cand}(q)=(w,k)$. A target with $\mathcal D_q\ne\varnothing$ is called supported. These definitions do not impose continuity or an expression class on a factorization.
	
	\begin{lemma}[Determining sets]\label{lem:determining-sets}
		The family $\mathcal D_q$ is upward closed. If it is nonempty, then
		$
		A_q:=\bigcap_{I\in\mathcal D_q}I
		=\{j\in \mathcal L_v:\mathcal L_v\setminus\{j\}\notin\mathcal D_q\}.
		$
		The statements that $\mathcal D_q$ is closed under pairwise intersection, that $A_q\in\mathcal D_q$, and that $\mathcal D_q$ has a unique inclusion-minimal member are equivalent. When these hold,
		$
		\mathcal D_q=\{I\subseteq \mathcal L_v:A_q\subseteq I\}.
		$
	\end{lemma}
	\begin{proof}
		If $I\in\mathcal D_q$ and $I\subseteq I'$, agreement on the semantics and the features in $I'$ implies agreement on those in $I$, and therefore implies agreement on $q$. This proves upward closure. A coordinate $j$ does not belong to the intersection of $\mathcal D_q$ exactly when some determining set excludes it. By upward closure, this is equivalent to $\mathcal L_v\setminus\{j\}\in\mathcal D_q$, proving the displayed identity.
		
		Because the ground set $\mathcal L_v$ is finite, a nonempty family $\mathcal D_q$ is finite. Pairwise intersection closure therefore implies that the intersection of all its members belongs to the family. Conversely, if $A_q\in\mathcal D_q$, upward closure and the definition of intersection give
		$
		I\in\mathcal D_q\ \Longleftrightarrow\ A_q\subseteq I,
		$
		which implies pairwise intersection closure and makes $A_q$ the unique inclusion-minimal member. If there is a unique inclusion-minimal member $I_{\min}$, every $I\in\mathcal D_q$ contains an inclusion-minimal member of $\mathcal D_q$, obtained by deleting elements while possible. Uniqueness gives $I_{\min}\subseteq I$. As $I_{\min}$ itself belongs to the family, its intersection is exactly $I_{\min}$, proving the remaining implication. The argument includes $\mathcal L_v=\varnothing$: a nonempty determining family is then $\{\varnothing\}$ and its least support is empty.
	\end{proof}
	
	\begin{proof}[Proof of Theorem~\ref{thm:least-selector}]
		By the fiber factorization criterion in Theorem~\ref{thm:pair}, a selector is admissible exactly when every mandatory target $q\in\mathcal T_v$ has $J_v\in\mathcal D_q$, and every optional target with $\operatorname{cand}(q)\in\widehat J$ has $J_v\in\mathcal D_q$. A mandatory target with an empty determining family consequently rules out every selector. Assume none exists and let $\mathcal F\subseteq\mathcal I$ be the set of forbidden vertices in the theorem.
		
		Lemma~\ref{lem:determining-sets} changes the remaining conditions into three finite requirements, namely $\mathcal B\subseteq\widehat J$\rev{,} every graph edge from a vertex of $\widehat J$ has its destination in $\widehat J$\rev{,} and $\widehat J\cap \mathcal F=\varnothing$. Indeed, the first requirement imposes each mandatory support. An edge $\operatorname{cand}(q)\to(v,j)$ imposes the necessary source feature $j\in A_q$ whenever the destination feature is selected. When the optional target is unsupported, its destination feature cannot be selected, which is exactly the third requirement. These conditions are also sufficient, because each supported required target then has its whole least support in the selected source state.
		
		Every admissible $\widehat J$ contains $\mathcal B$ and is closed under the directed edges. Induction on path length shows $\mathcal R\subseteq\widehat J$. Thus $\mathcal R\cap \mathcal F\ne\varnothing$ implies infeasibility. If $\mathcal R\cap \mathcal F=\varnothing$, the set $\mathcal R$ contains $\mathcal B$, is closed under every edge by the definition of reachability, and avoids $\mathcal F$. It satisfies all three requirements and is admissible. Because it is contained in every admissible selector, it is the unique least selector. Any distinct admissible selector strictly contains it and hence has greater cardinality. If a cost is coordinatewise nondecreasing, inclusion instead gives that its cost at $\mathcal R$ is no greater than at any admissible selector\rev{. Cost} minimizers need not be unique when some coordinates have zero cost. Cycles require no additional assumption, because reachability uses finite paths, and edge closure already includes every successor of a reachable vertex.
	\end{proof}
	\begin{algorithm}[!htbp]
		\caption{\rev{Recognizing the structural condition for one target}}\label{alg:recognize}
		\rev{\begin{minipage}{\linewidth}\begin{algorithmic}[1]
					\Require A target $q\in\mathcal T_v$ and a sound, complete, terminating scalar fiber verifier.
					\If{$\mathcal L_v\notin\mathcal D_q$}
					\State \Return unsupported.
					\EndIf
					\State $A_q\gets\{j\in \mathcal L_v:\mathcal L_v\setminus\{j\}\notin\mathcal D_q\}$, with one verifier call for each $j$.
					\If{$A_q\in\mathcal D_q$}
					\State \Return supported and intersection-closed, with least support $A_q$.
					\EndIf
					\State \Return supported and not intersection-closed.
		\end{algorithmic}\end{minipage}}
	\end{algorithm}
	\begin{proof}[Proof of Proposition~\ref{prop:recognize-support}]
		Upward closure implies $\mathcal D_q=\varnothing$ exactly when $\mathcal L_v\notin\mathcal D_q$, so the first scalar fiber query recognizes unsupported targets. For a supported target, the next $N_v$ queries compute the intersection $A_q$ by Lemma~\ref{lem:determining-sets}, whether or not the structural condition holds. The final query checks that this intersection determines $q$. By the same lemma, it succeeds exactly when the determining family is intersection-closed. A failed final query \rev{witnesses} that the structural condition fails\rev{, but} does not by itself prove that the discovery problem is infeasible. A successful final query certifies the least support. If $N_v=0$, the same full-set query can also serve as the final query, and the stated upper bound remains valid.
		
		There are at most $N_v+2$ queries for each target in $\mathcal T_v$. Once the supports are known, building the graph and computing reachability take
		$
		O\!\left(|\mathcal I|+\sum_v|\mathcal T_v|+\sum_{q:\mathcal D_q\ne\varnothing}|A_q|\right)
		$
		elementary operations. For explicitly tabulated finite state domains with exact rational entries, one determinacy query can enumerate all state pairs and compare the semantic values, selected feature values, and target values. The number and bit complexity of these comparisons are polynomial in the table length. Evaluating the supplied transitions and target functions is included in the table representation\rev{, and the polynomial-time claim covers only this representation}.
	\end{proof}
	
	\begin{proposition}[Product feature images]\label{prop:product-feature-images}
		For $\bar s\in s_v(X_v)$, define $Y_{v,\bar s}=\{(f_{v,j}(x))_{j\in \mathcal L_v}:x\in X_v,\ s_v(x)=\bar s\}$. Suppose for every $v$ and every $\bar s\in s_v(X_v)$ this nonempty feature image satisfies
		$
		Y_{v,\bar s}=\prod_{j\in \mathcal L_v}\pi_j(Y_{v,\bar s}).
		$
		Then every nonempty determining family $\mathcal D_q$ is intersection-closed, for every target function $q:X_v\to\mathbb R$.
	\end{proposition}
	\begin{proof}
		Take $I,I'\in\mathcal D_q$ and states $x,x'\in X_v$ that have the same semantic value $\bar s$ and agree on all features in $I\cap I'$. Specify a feature vector by taking its coordinates in $I$ from $x$, its coordinates in $I'\setminus I$ from $x'$, and its remaining coordinates from $x$. Agreement on $I\cap I'$ makes these assignments consistent. Every assigned value belongs to the appropriate coordinate projection of $Y_{v,\bar s}$, so the product condition gives a state $x''\in X_v$ with this feature vector and semantic value $\bar s$. The states $x,x''$ agree on all features in $I$, while $x'',x'$ agree on all features in $I'$. Therefore $q(x)=q(x'')=q(x')$, proving $I\cap I'\in\mathcal D_q$. This argument does not require the full feature extractor to be injective. For an empty library the image is the singleton containing the empty tuple, as is the product indexed by the empty set, and the claim still holds.
	\end{proof}
	
	The product condition is sufficient but not necessary and may fail when candidate functions substitute for one another\rev{.} Proposition~\ref{prop:recognize-support} remains exact in that case.
	
	\paragraph{A nonlinear cyclic example.}
	Take one type with $X=[0,1]^3$, semantic coordinate $s(x)=x_0$, response $r=s$, candidate features $f_1(x)=x_1^2$, $f_2(x)=x_2^2$, and the self-loop
	$
	F(x_0,x_1,x_2)=\bigl((x_0+x_1^2)/2,\ x_1x_2,\ x_1\bigr).
	$
	Every coordinate of $F(x)$ lies in $[0,1]$, so this is a transition from $X$ to itself. For each semantic value, the joint candidate image is $[0,1]^2$, satisfying Proposition~\ref{prop:product-feature-images}. The least supports are
	$
	A_{s\circ F}=\{1\},
	\; A_r=\varnothing,
	\; A_{f_1\circ F}=\{1,2\},
	\; A_{f_2\circ F}=\{1\}.
	$
	For the optional targets these follow from $f_1\circ F=f_1f_2$ and $f_2\circ F=f_1$. Each stated nonempty support is necessary: to test dependence on one feature, hold the other feature at one and vary the tested feature between zero and one\rev{. For} $s\circ F$ hold $x_0$ fixed and vary $x_1$. The mandatory semantic successor first requires feature $1$, whose update then requires feature $2$\rev{. Updating} feature $2$ again requires feature $1$. The unique least selector is consequently $\{1,2\}$, with exact update
	$
	g(z_0,z_1,z_2)=\bigl((z_0+z_1)/2,\ z_1z_2,\ z_1\bigr).
	$
	The response alone needs no auxiliary coordinate, whereas reproducing all subsequent semantic states needs both. The example therefore uses the interaction between selection and recursive update requirements.
	
	If a third feature $f_3(x)=x_2^4$ is supplied, the joint feature image no longer has the product form. Both $\{1,2\}$ and $\{1,3\}$ are admissible. For the latter, use
	$
	g(z_0,z_1,z_3)=\bigl((z_0+z_1)/2,\ z_1\sqrt{z_3},\ z_1^2\bigr)
	$
	on its extractor image. Their intersection $\{1\}$ is not admissible, since states $(0,1,0)$ and $(0,1,1)$ agree on $s,f_1$ but have different values of $f_1\circ F$. Each of the two selectors is inclusion-minimal. Without feature $1$, the semantic successor is not determined, and without its other coordinate, the update of feature $1$ is not determined. This is a statement about unrestricted deterministic admissibility\rev{. A} prescribed program syntax may exclude the square-root update.
	
	\section{A complexity boundary for transition closure}\label{app:dynamic-hardness}
	\begin{proof}[Proof of Theorem~\ref{thm:dynamic-hardness}]
		
		Reduce from Vertex Cover \citep{Karp1972}. Let $H=(V_H,E_H)$ be a finite simple undirected graph. Introduce a label set $\mathcal G=\{\mathsf A,\mathsf B\}\cup\{\mathsf P_{\bar e},\mathsf Q_{\bar e}:\bar e\in E_H\}$ and put $d_{\rm lab}=|\mathcal G|$. For $\mathsf g\in\mathcal G$, let $\mathbf e_{\mathsf g}\in\mathbb R^{d_{\rm lab}}$ be the corresponding standard basis vector. The low-level state is $(\mu,\zeta)\in\mathbb R^{d_{\rm lab}+1}$, with domain
		\begin{equation}\label{eq:dynamic-domain}
			X=\{(\mathbf e_{\mathsf g},\zeta):\mathsf g\in\mathcal G,\ 0\le \zeta\le1\}.
		\end{equation}
		This is a nonempty compact rational semialgebraic set. A polynomial-size description is given by $\mu_{\mathsf g}(\mu_{\mathsf g}-1)=0$ for every $\mathsf g\in\mathcal G$, $\sum_{\mathsf g\in\mathcal G}\mu_{\mathsf g}=1$, and $0\le \zeta\le1$.
		Let $\Pi$ be the permutation matrix swapping $\mathsf A$ with $\mathsf B$ and $\mathsf P_{\bar e}$ with $\mathsf Q_{\bar e}$ for every edge $\bar e$. The sole transition is
		\begin{equation}\label{eq:dynamic-transition}
			F(\mu,\zeta)=(\Pi \mu,\zeta).
		\end{equation}
		It is linear, maps $X$ onto itself, and satisfies $F^2=\Id$. The semantic map and response are
		\begin{equation}\label{eq:dynamic-semantic}
			s(\mu,\zeta)=(\mu,\mu_{\mathsf B}\zeta),\; r(\mu,\zeta)=0.
		\end{equation}
		Index the candidate library by $\{0\}\cup V_H$, which can be relabeled as $\{1,\ldots,|V_H|+1\}$ without changing the instance, and define
		\begin{equation}\label{eq:dynamic-library}
			\begin{gathered}
				f_0(\mu,\zeta)=\zeta\left(\mu_{\mathsf A}+\sum_{\bar e\in E_H}\mu_{\mathsf Q_{\bar e}}\right),\\
				f_i(\mu,\zeta)=\zeta\sum_{\bar e\in E_H:i\in \bar e}\mu_{\mathsf P_{\bar e}}\;(i\in V_H).
			\end{gathered}
		\end{equation}
		All supplied functions have rational coefficients and degree at most two. The graph incidence lists give a polynomial-size sparse description. For every vertex incident to an edge, $f_i$ is not the restriction of an affine function of $(\mu,\zeta)$ to $X$: its slope in $\zeta$ is one on an incident $\mathsf P_{\bar e}$ segment and zero on the $\mathsf A$ segment, whereas an affine function of $(\mu,\zeta)$ has the same slope in $\zeta$ on every segment. The same argument applies to $f_0$, using the $\mathsf A$ and $\mathsf B$ segments. Isolated vertices can be removed from the source graph without changing its minimum vertex-cover size.
		
		We classify every pair with equal semantics. The semantic coordinates $\mu$ force the pair to have the same label. On the $\mathsf B$ segment, the last semantic coordinate is $\zeta$, so equal semantics imply equal low-level states and produce no clause. On any other segment, two states with distinct values of $\zeta$ have equal semantics. For these pairs, every nonconstant candidate or successor quantity is equal to $\zeta$, so its values differ precisely when the corresponding coefficient is one. The complete list of nontrivial clauses is as follows.
		
		On the $\mathsf A$ segment, only $f_0$ varies with $\zeta$, while the successor lies on $\mathsf B$ and has last semantic coordinate $\zeta$. This yields the mandatory clause $b_0$. Every optional successor coordinate vanishes on $\mathsf B$, so the $\mathsf A$ segment yields no further clause. On $\mathsf P_{\bar e}$, where $\bar e=\{i,i'\}$, exactly $f_i$ and $f_{i'}$ vary with $\zeta$. The successor lies on $\mathsf Q_{\bar e}$, where exactly $f_0$ varies with $\zeta$. The successor semantics are constant in $\zeta$. This yields $\neg b_0\lor b_i\lor b_{i'}$. On $\mathsf Q_{\bar e}$, exactly $f_0$ varies with $\zeta$, while the successor lies on $\mathsf P_{\bar e}$ and exactly $f_i$ and $f_{i'}$ vary with $\zeta$. This yields $\neg b_i\lor b_0$ and $\neg b_{i'}\lor b_0$. Responses give no clauses because they are constant. Pairs with identical values of $\zeta$ give no clause. Consequently the complete nontrivial state-pair condition is
		\begin{equation}\label{eq:dynamic-clauses}
			\begin{split}
				b_0\ \land\!\bigwedge_{\{i,i'\}\in E_H}
				\bigl[&(\neg b_0\lor b_i\lor b_{i'})\\
				&\land(\neg b_i\lor b_0)\land(\neg b_{i'}\lor b_0)\bigr].
			\end{split}
		\end{equation}
		Theorem~\ref{thm:pair} therefore gives
		\begin{equation}\label{eq:dynamic-cover}
			\begin{split}
				&J\text{ is admissible}\ \Longleftrightarrow\\
				&0\in J\text{ and }J\cap V_H\text{ is a vertex cover of }H.
			\end{split}
		\end{equation}
		In particular, all mandatory conditions are satisfied by the singleton selector $\{0\}$. The need to cover edges arises entirely from the successor requirements for this selected coordinate. The minimum number of auxiliary coordinates is exactly $1+\tau(H)$, where $\tau(H)$ is the minimum vertex-cover size. The decision threshold $\bar k$ for Vertex Cover becomes $\bar k+1$ for the constructed instance. This is a polynomial-time many-one reduction and proves the stated NP-hardness. Replacing $F$ by the identity makes every selected coordinate update by identity\rev{. The} empty selector is then admissible because its semantics also update by identity and its response is constant.
		
		For completeness, admissibility in this construction does not require expressive update formulas. Given a vertex cover $C$, write a retained state as $(\mu,z_{\rm sem},z_0,(z_i)_{i\in C})$, where $z_{\rm sem}=\mu_{\mathsf B}\zeta$ and $z_i=f_i(\mu,\zeta)$. For each edge $\bar e$, choose an endpoint $i_{\bar e}\in C\cap \bar e$. On the image of the extractor, define
		\begin{equation}\label{eq:dynamic-update}
			\begin{gathered}
				\mu'=\Pi \mu,\; z_{\rm sem}'=\mu_{\mathsf A}z_0,\\
				z_0'=z_{\rm sem}+\sum_{\bar e\in E_H}\mu_{\mathsf P_{\bar e}}z_{i_{\bar e}},\\
				z_i'=z_0\sum_{\bar e\in E_H:i\in \bar e}\mu_{\mathsf Q_{\bar e}}\;(i\in C).
			\end{gathered}
		\end{equation}
		These are branch-free polynomials of degree at most two. On $\mathsf A$, $z_0=\zeta$ and the formulas produce the semantic coordinate $z_{\rm sem}'=\zeta$ at $\mathsf B$. On $\mathsf B$, $z_{\rm sem}=\zeta$ and they produce $z_0'=\zeta$ at $\mathsf A$. On $\mathsf P_{\bar e}$, the chosen endpoint feature equals $\zeta$, producing $z_0'=\zeta$ at $\mathsf Q_{\bar e}$. All selected successor vertex features vanish. On $\mathsf Q_{\bar e}$, $z_0=\zeta$, producing exactly the selected endpoint features at $\mathsf P_{\bar e}$. The successor root feature vanishes. In every case the other displayed quantities have the required zero values. This verifies all transition identities on $X$\rev{. The} readout is the constant zero polynomial. Thus the same reduction on the segment domain remains valid if admissibility is additionally required to have polynomial updates of degree at most two.
		
		The polynomial hardness construction also extends to the full-dimensional rational box $\widetilde X=[0,1]^{d_{\rm lab}+1}$, with exactly the same functions defined in \eqref{eq:dynamic-transition}, \eqref{eq:dynamic-semantic}, and \eqref{eq:dynamic-library}. The permutation transition preserves this box. The witnesses at $\mu=\mathbf e_{\mathsf A}$ still force the root coordinate, and those at $\mu=\mathbf e_{\mathsf P_{\bar e}}$ still force the selection of an endpoint for every edge. Thus every admissible selector must have the form in \eqref{eq:dynamic-cover}. Conversely, suppose $0\in J$ and $C=J\cap V_H$ is a vertex cover. Consider two states with the same extracted value. Their $\mu$ coordinates agree because $\mu$ is included in the semantics. If their $\zeta$ coordinates agree, the states are identical. If they differ, equality of the last semantic coordinate, the root coordinate, and every selected vertex coordinate gives
		\begin{equation}\label{eq:dynamic-box-fiber}
			\begin{gathered}
				\mu_{\mathsf B}=0,\; \mu_{\mathsf A}+\sum_{\bar e\in E_H}\mu_{\mathsf Q_{\bar e}}=0,\\
				\sum_{\bar e\in E_H:i\in \bar e}\mu_{\mathsf P_{\bar e}}=0\;(i\in C).
			\end{gathered}
		\end{equation}
		All entries of $\mu$ are nonnegative. The first two equalities therefore imply $\mu_{\mathsf A}=\mu_{\mathsf B}=\mu_{\mathsf Q_{\bar e}}=0$ for every edge. Each edge has an endpoint in $C$, so the last family also implies $\mu_{\mathsf P_{\bar e}}=0$ for every edge. Hence $\mu=0$. At such states all semantic and candidate coordinates, before and after $F$, are zero, so every required successor value agrees. The response is constant. Theorem~\ref{thm:pair} proves admissibility and establishes \eqref{eq:dynamic-cover} on $\widetilde X$, proving NP-hardness on the full-dimensional box. The root alone still satisfies every mandatory condition. If equal root values occur with different $\zeta$, then $\mu_{\mathsf A}+\sum_{\bar e} \mu_{\mathsf Q_{\bar e}}=0$, which implies that the successor semantic coordinate $\mu_{\mathsf A}\zeta$ agrees. Thus this extension preserves the distinction between the forced root and the combinatorial optional-update obligations.
		
		The quadratic formulas in \eqref{eq:dynamic-update} use the one-hot domain and \rev{are stated only there}. Deterministic high-level updates on the box can instead be given explicitly. Define $\mu_{\rm sum}=\mu_{\mathsf B}+\mu_{\mathsf A}+\sum_{\bar e}\mu_{\mathsf Q_{\bar e}}+\sum_{i\in C}\sum_{\bar e\in E_H:i\in \bar e}\mu_{\mathsf P_{\bar e}}$ and $z_{\rm sum}=z_{\rm sem}+z_0+\sum_{i\in C}z_i$. On the extractor image, $z_{\rm sum}=\zeta \mu_{\rm sum}$. When $\mu_{\rm sum}>0$, recover $\zeta=z_{\rm sum}/\mu_{\rm sum}$ and substitute this value into the supplied successor functions. When $\mu_{\rm sum}=0$, nonnegativity and the cover property imply $\mu=0$, so all successor semantic and retained auxiliary values are zero. These maps are well defined on the extractor image. This piecewise rational construction \rev{only exhibits} deterministic updates.
		
		To obtain a finite rational instance, replace $[0,1]$ in \eqref{eq:dynamic-domain} by $\{0,1\}$. There are $2d_{\rm lab}=4+4|E_H|$ states. The transition still permutes these states involutively, and every semantic, feature, and response value is zero or one. The preceding pair classification remains exact because each nontrivial pair is witnessed by the two endpoints of its segment. Explicitly writing the rational states and all function evaluation tables takes polynomial space and time. Hence the restricted finite-domain problem is NP-hard.
		
		For membership in NP, consider any instance given by finite rational state lists and explicit transition, semantic, candidate, and response tables. A certificate specifies the selected indices at each type. Its size is polynomial in the input, and its cardinality can be checked directly. Enumerate every source-state pair at every type. Whenever their selected extractors agree, compare all mandatory and selected optional successor coordinates for every outgoing transition, and compare every specified response. Exact equality of listed rational values is decidable in polynomial bit time, and the number of such comparisons is polynomial in the explicit input length. The factorization criterion in Theorem~\ref{thm:pair} makes these checks necessary and sufficient, proving membership in NP. This NP-membership argument \rev{covers only} the explicit finite representation.
		
		Finally suppose an explicit collection of state-pair clauses has distinguishing sets of size at most one. A mandatory clause is either a positive unit $b_j$ or the empty disjunction, which immediately proves infeasibility. An optional clause is either a negative unit $\neg b_k$ or an implication $b_k\Rightarrow b_j$. Let $\mathcal B$ be the indices appearing in positive units and $\mathcal F$ those appearing in negative units. Form a directed graph with an arc $k\to j$ for each implication, and let $\mathcal R$ be the vertices reachable from $\mathcal B$, including $\mathcal B$. If $\mathcal R\cap \mathcal F\ne\varnothing$, no satisfying selector exists because every satisfying selector must contain $\mathcal R$. Otherwise the selector $\mathcal R$ satisfies every positive and negative unit and every implication, and it is contained in every satisfying selector. It is therefore the unique least admissible selector and in particular a minimum-cardinality one. Graph construction and reachability take time linear in the explicit clause representation. In the NP-hard construction described by \eqref{eq:dynamic-clauses}, all mandatory clauses are units and all distinguishing sets have size at most two. This proves the claimed boundary.
	\end{proof}
	
	\section{Complexity of selecting auxiliary variables}\label{app:hardness}
	\begin{theorem}[Hardness of auxiliary-state selection]\label{thm:hardness}
		Deciding whether a library contains an admissible selector with at most $\bar k$ auxiliary coordinates is NP-hard, even with one type, an identity transition, a compact box domain, one nonconstant linear semantic coordinate, and one linear response. Under the same identity-transition restriction, with rational affine semantic maps, candidate features, and responses on a full-dimensional rational box, the decision problem with affine high-level formulas is NP-complete.
	\end{theorem}
	\begin{proof}[Proof of Theorem~\ref{thm:hardness}]
		Consider an instance of Exact Cover by 3-Sets, with universe $U=\{1,\ldots,3\bar k\}$ and triples $\Gamma_1,\ldots,\Gamma_N\subseteq U$. The question is whether $\bar k$ of these triples are pairwise disjoint and cover $U$. We reduce from Exact Cover by 3-Sets.
		
		The constructed instance has one type with domain $X=[-1,1]^{3\bar k+1}$ and the identity transition. Its semantic map, candidate features, and response are
		\begin{equation}\label{eq:x3c}
			\begin{gathered}
				s(x)=x_0,\; f_j(x)=\sum_{i\in \Gamma_j}x_i,\\
				r(x)=x_0+\sum_{i=1}^{3\bar k}x_i.
			\end{gathered}
		\end{equation}
		All coefficients are integers of bounded size, and the construction has size polynomial in the instance. Suppose a selector $J$ of size at most $\bar k$ admits a deterministic output map. If an index $i\in U$ belongs to none of the selected triples, then $x_i$ can vary while every other coordinate is held fixed. The semantic variable and every selected feature remain unchanged, but $r$ changes. This contradicts output factorization. Thus the selected triples cover all $3\bar k$ elements. Since each selected triple has size three, at most $\bar k$ selected triples can cover all $3\bar k$ elements only when exactly $\bar k$ triples are selected and they are pairwise disjoint. Thus they form an exact cover.
		
		Conversely, for an exact cover $J$, the extracted state has the identity update and the affine response
		\begin{equation}\label{eq:x3creadout}
			o(z)=z_0+\sum_{j\in J}z_j,
		\end{equation}
		where the optional coordinates are indexed by their chosen triples for this display. This reproduces $r$ exactly. Therefore, the existence of a selector of size at most $\bar k$ is equivalent to the existence of an exact cover. The necessity argument allows arbitrary deterministic readouts, so the hardness does not arise from a restriction on the degree of the output formula.
		
		For membership in NP in the affine rational-input subcase, a certificate consists of the selected indices. Every required affine identity on a full-dimensional rational box is an equality of finitely many rational coefficients. Gaussian elimination decides feasibility in polynomial time. Equivalently, a consistent rational linear system has a rational basic solution with polynomial encoding length. Thus the restricted decision problem is in NP and is NP-complete.
	\end{proof}
	The input to this complexity statement is the library and the permitted affine formula class, not an explicit list of all $2^N$ selectors. \rev{An enumeration procedure can still be} polynomial in the length of an explicitly listed template family. Such a family may itself be exponentially large in the library representation used by the hardness result. \rev{The hardness concerns the worst case over instances.}
	
	\section{Finite numerical synthesis with a positive margin}\label{app:gap}
	
	For a fixed template, let the coefficient vector $\theta$ range over the cube $\Theta_S=[-B_S,B_S]^{p_S}$, where $B_S$ is a positive rational number. The error cannot exceed the specified bound, and the calculated value cannot exceed the given range. Both requirements are written as scalar constraints. Their indices form a finite set $\mathcal H_S$, and each constraint has the form
	$
	h_\nu(\xi;\theta)=\phi_\nu(\xi)^\trans\theta-\beta_\nu(\xi)\le0,
	\;\xi\in\Omega_\nu,\ \nu\in\mathcal H_S.
	$
	Here $\xi$ is a point of the domain $\Omega_\nu$, $\phi_\nu(\xi)$ gives the multipliers of the coefficients, and $\beta_\nu(\xi)$ gives the upper limit. The domains $\Omega_\nu$ are compact rational boxes or compact sets with computable finite nets and known covering radii. All functions can be computed to a guaranteed precision and have a pre-defined, computable modulus of continuity. It bounds the change in $h_\nu$ when $\xi$ changes by a certain distance, and this holds true for all $\theta$ in $\Theta_S$. A known positive rational $L_S$ bounds $\norm{\phi_\nu(\xi)}_1$ for every constraint and point, so every constraint is $L_S$-Lipschitz in $\theta$ in the maximum norm.
	
	A rational margin $\delta>0$ is fixed. Relaxing a constraint replaces its right-hand side $0$ with $\delta$. The sample solver solves the accumulated finite feasibility problem, returning either a coefficient vector satisfying all sampled inequalities with right-hand side $\delta/4$ or a certificate that no coefficient vector satisfies them with right-hand side zero. The verifier returns either a certificate that every constraint is at most $\delta$ on its full domain or a point where some constraint exceeds $\delta/2$. These thresholds overlap to ensure that no decision depends on exact equality at a threshold.
	
	\begin{theorem}[Terminating numerical synthesis]\label{thm:gap}
		Under the preceding compactness and evaluation assumptions, both subroutines have finite implementations. The resulting loop terminates with a program satisfying $h_\nu\le\delta$ uniformly, or correctly rejects the existence of a program satisfying $h_\nu\le0$ uniformly. For $p_S\ge1$ the number of verification calls is at most
		\[	
		\left\lceil\left(1+\frac{8B_SL_S}{\delta}\right)^{p_S}\right\rceil.
		\]
		For $p_S=0$ a single verification call suffices.
	\end{theorem}
	A rejected vector violates some constraint by more than $\delta/2$, while each subsequent proposal takes a value of at most $\delta/4$ on the corresponding sampled constraint. Therefore, by the $L_S$-Lipschitz bound, distinct proposals are more than $\delta/(4L_S)$ apart in the maximum norm. A packing argument on $\Theta_S$ yields
	\[
	\left\lceil\left(1+\frac{8B_SL_S}{\delta}\right)^{p_S}\right\rceil.
	\]
	The same type of packing argument is used in robust counterexample-guided synthesis for control \citep{ravanbakhsh2015counterexample}. A certified coefficient grid provides a finite implementation of the sample solver, while finite covers constructed from the modulus of continuity provide a finite implementation of the verifier. Neither construction requires exact evaluation of transcendental numbers. The rest of this appendix provides the precision thresholds and the termination proof.
	
	Cost-ordered search compares feasibility before and after relaxation. If any template is feasible before relaxation, the search returns a program feasible after relaxation, whose cost does not exceed the minimum cost among templates feasible before relaxation. Exact state-pair clauses can only be reused if they still hold at the current search tolerance.
	
	\subsection{Effective assumptions}
	A fixed template is used, with its subscript omitted when unambiguous. The coefficient set is $\Theta=[-B,B]^p$, with positive rational $B$. For each constraint, $\Omega_\nu$ is a compact rational box. Evaluating $h_\nu(\xi;\theta)$ at rational $\xi,\theta$ returns rational lower and upper bounds with arbitrarily prescribed width. Using a given effective uniform modulus, a finite net can be constructed on which the variation of $h_\nu$ is at most any prescribed positive rational tolerance, uniformly over $\theta\in \Theta$. These finitely many moduli can be replaced by their maximum.
	
	The coefficient-sensitivity condition is
	\begin{equation}\label{eq:coefflip}
		\begin{gathered}
			|h_\nu(\xi;\theta)-h_\nu(\xi;\theta')|
			\le L\norm{\theta-\theta'}_\infty,\\
			L\ge\sup_{\nu,\xi}\norm{\phi_\nu(\xi)}_1,\;L>0,
		\end{gathered}
	\end{equation}
	where $L$ is a positive rational number. It can strictly exceed this supremum, including when every coefficient row is zero. For general compact domains, the same construction requires finite nets of computable points within the domain and certified covering radii. Compactness alone, without these effective data, is not the algorithmic assumption.
	
	Polynomial expressions on boxes satisfy these requirements, with coefficient-based derivative bounds. Fixed compositions of computable smooth primitives also satisfy them, provided range and derivative bounds are given and all divisions, logarithms, and square roots stay within certified valid domains. Positive normalization stabilizers and positive softmax denominators are relevant examples, but a bound on the entire composition must still be obtained. Observing bounded values at only finitely many activations does not establish this condition.
	
	\subsection{A terminating sample solver}
	Given a finite sample set, construct a rational tensor grid $G\subseteq \Theta$ with covering radius at most $\delta/(8L)$ in the maximum norm. It suffices to subdivide each coordinate interval into segments no wider than $\delta/(4L)$. At each grid point, evaluate each sampled constraint in a rational interval of width at most $\delta/16$. Return any grid point where every upper endpoint is at most $\delta/4$. If no such point exists, return an infeasibility certificate for the original finite sample system.
	
	This procedure is sound because each accepted upper endpoint bounds the corresponding exact value. To prove the negative claim, suppose a coefficient vector $\theta_*$ satisfies each sampled inequality with right-hand side zero. Then some grid point $\hat\theta$ satisfies $\norm{\hat\theta-\theta_*}_\infty\le\delta/(8L)$. By \eqref{eq:coefflip}, each exact sampled value at $\hat\theta$ is at most $\delta/8$. Therefore, its upper endpoint is at most $3\delta/16<\delta/4$, and this grid point would have been accepted. This is a contradiction.
	
	Rejection also has an explicit finite certificate. For each grid point, select a sampled constraint whose upper endpoint exceeds $\delta/4$. Its lower endpoint exceeds $3\delta/16$. Within the coefficient ball of radius $\delta/(8L)$ centered at this grid point, the same constraint everywhere exceeds $\delta/16>0$. These balls cover $\Theta$. Therefore, their interval bounds and the coefficient Lipschitz bound exclude every coefficient vector satisfying the original constraints. No exact comparison between transcendental constants is used.
	
	This grid serves only to establish completeness. A certified linear-inequality solver or a branch-and-bound procedure can be used instead, provided the same soundness and completeness requirements are met at the stated tolerances. Heuristic optimizers without these guarantees can propose candidates, but cannot justify rejection or the complete cost comparison.
	
	\subsection{A terminating verifier}
	An empty constraint family is accepted directly. Otherwise, for a fixed rational proposal $\theta$, construct finite nets on all constraint domains using the effective modulus such that every domain point is within variation $\delta/16$ of some net point. Evaluate each constraint at its net points in intervals of width at most $\delta/16$. Let $h_{\max}$ be the largest upper endpoint of these finitely many intervals. If $h_{\max}+\delta/16\le\delta$, accept, because every full-domain constraint is then at most $\delta$.
	
	Otherwise, select the point attaining $h_{\max}$. Its lower endpoint is strictly greater than $14\delta/16$, thus greater than $\delta/2$. It is a certified counterexample of the required type. All comparisons involve only rational interval endpoints, so they terminate even if an exact function value happens to fall on a threshold. This construction uses one sufficiently fine finite cover. Adaptive subdivision might be more economical, but the existence proof does not require it.
	
	\subsection{Proof of Theorem~\ref{thm:gap}}
	\begin{proof}
		The preceding constructions establish the existence of finite subroutines with the stated specifications. Every proposed coefficient vector satisfies all previous sampled constraints with value at most $\delta/4$. If the verifier rejects proposal $\theta^{(i)}$, it supplies $(\nu_i,\xi_i)$ with
		\begin{equation}\label{eq:separationvalues}
			\begin{gathered}
				h_{\nu_i}(\xi_i;\theta^{(i)})>\delta/2,\\
				h_{\nu_i}(\xi_i;\theta^{(j)})\le\delta/4\;(j>i).
			\end{gathered}
		\end{equation}
		Equation~\eqref{eq:coefflip} implies that any two distinct proposals have maximum-norm distance greater than $\delta/(4L)$. This includes the final accepted proposal, if any.
		
		Let $\ell_{\rm pack} =\delta/(4L)$. The open cubes of maximum-norm radius $\ell_{\rm pack}/2$ centered at the proposals are disjoint. Each has volume $\ell_{\rm pack}^p$ and lies in $[-B-\ell_{\rm pack}/2,B+\ell_{\rm pack}/2]^p$. If there are $N_{\rm prop}$ proposals, comparison of volumes gives
		\begin{equation}\label{eq:packingproof}
			\begin{gathered}N_{\rm prop}\ell_{\rm pack}^p\le(2B+\ell_{\rm pack})^p,\\
				N_{\rm prop}\le\left(1+\frac{8BL}{\delta}\right)^p.\end{gathered}
		\end{equation}
		An infinite run would contain finite initial segments exceeding this bound, which is impossible. The loop must therefore reach verifier acceptance or sample-solver rejection.
		
		Acceptance certifies the full relaxed inequalities by the verifier specification. Sample-solver rejection proves that no coefficient vector satisfies all sampled inequalities before relaxation and hence no coefficient vector satisfies every original requirement. Conversely, any coefficient vector satisfying all original constraints also satisfies every sampled system before relaxation, so the sample solver cannot reject while such a vector exists. Termination must then yield a program satisfying the relaxed constraints. This proves all alternatives and the verification-call bound. When $p=0$, the empty coefficient vector is the only proposal. An accepting verifier certifies it\rev{. A} returned constraint exceeding $\delta/2$ immediately refutes feasibility for the original constraints.
	\end{proof}
	The bound concerns coefficient dimension, not the input-state dimension. The latter affects the size of the verification covers and can dominate all computation. The finite iteration bound is therefore not a practical runtime estimate.
	
	\subsection{Two-tolerance cost comparison}
	\begin{proposition}\label{prop:bicriteria}
		For a finite cost-ordered template family satisfying Theorem~\ref{thm:gap}, let $S_*$ be a least-cost template with a coefficient vector satisfying every original constraint. The numerical outer loop returns a program satisfying the relaxed constraints uniformly at cost at most $c(S_*)$. If it rejects all templates, none has a coefficient vector satisfying the original constraints.
	\end{proposition}
	\begin{proof}
		Each fixed-template loop terminates. It cannot reject a template feasible for the original constraints. Consequently, if no earlier template is accepted, the loop for $S_*$ must accept a program satisfying the relaxed constraints. Every earlier accepted template has no greater cost. If all loops reject, their sound negative statements cover every member of the finite family.
	\end{proof}
	A template feasible only after relaxation may be rejected. Therefore the proposition does not compare the returned cost with the minimum cost under the relaxed constraints, and exhaustive numerical rejection does not establish nonexistence at the accepted error tolerance.
	
	The exact greatest-selector preprocessing is not used automatically in this numerical outer loop. Its deletions are necessary for exact factorization, and a program with small nonzero approximation errors may legitimately retain a coordinate deleted by the exact procedure. Sound quantitative pair clauses from Proposition~\ref{prop:mainpairerror} can be used instead when their thresholds match the accepted error bounds.
	
	Before relaxation, let $\varepsilon_e$ be the one-step error allowed on edge $e$ and $\varepsilon_v^{\rm out}$ the output error allowed at type $v$. If a pair's semantic-successor gap exceeds $2(\varepsilon_e+\delta)$, any selector that cannot distinguish the pair is excluded. If the difference exceeds the same threshold for the next value of a candidate auxiliary variable, only those selectors that also retain that variable are excluded. For a response, the threshold is $2(\varepsilon_v^{\rm out}+\delta)$. Selectors that are not excluded still need synthesis and verification to determine their feasibility.
	
	\section{Domain certificates and finite execution}\label{app:execution}
	
	\subsection{Domain invariance must be part of synthesis}
	For each selected extractor, let $Z_v\subseteq\R^{d_v}$ be a given compact box containing $\alpha^J_v(X_v)$, with containment certified independently of $\theta$. Denote its coordinate endpoints by $\underline z_v$ and $\overline z_v$. For each retained variable, the difference between the next value calculated by the program and the true one cannot exceed $\varepsilon_e$ before relaxation. This requirement is written in both positive and negative directions as constraints of the form in Appendix~\ref{app:gap}. This bounds the one-step error by $\varepsilon_e+\delta$. The same applies to each output, with threshold $\varepsilon_v^{\rm out}$. Under the relaxed certificate, exact invariance of the boxes $Z_v$ is enforced by the additional constraints
	\begin{equation}\label{eq:invariance}
		\begin{gathered}
			\underline z_{\dst(e),j}+\delta-g^S_{e,j}(z;\theta)\le0,\\
			g^S_{e,j}(z;\theta)-\overline z_{\dst(e),j}+\delta\le0
		\end{gathered}
	\end{equation}
	for every $z\in Z_{\src(e)}$ and every retained variable $j$. They remain affine in the unknown coefficients, and relaxing their right-hand sides to $\delta$ yields $g^S_e(Z_{\src(e)})\subseteq Z_{\dst(e)}$. The original constraints require the new value to be at least $\delta$ away from the box boundary. Therefore, even if there are programs that do not go out of bounds, these constraints may still have no solution. This restriction matters only on cycles, where a box must map into itself. After a finite horizon is unfolded into an acyclic graph, each stage has its own box, so whenever the template stays defined on the larger boxes, a declared family of boxes growing slightly from stage to stage absorbs this margin.
	
	\begin{corollary}[Cost and execution certificate]\label{cor:execution}
		Under Theorem~\ref{thm:gap}, cost-ordered search returns a program feasible after relaxation or correctly rejects feasibility of every template before relaxation. If any template is feasible before relaxation, the returned cost is no greater than the minimum cost among templates feasible before relaxation. The returned program preserves the high-level boxes and satisfies
		\[
		\norm{\alpha^J_{\dst(e)}(F_e(x))-g^S_e(\alpha^J_{\src(e)}(x);\theta)}_\infty
		\le \varepsilon_e+\delta
		\]
		throughout each source domain, with output error at most $\varepsilon_v^{\rm out}+\delta$.
	\end{corollary}
	This guarantee, proved below, applies to actual iterations of the synthesized program. Once initialized, the high-level program uses its own state and formulas and does not re-extract the state from the original activation at each boundary. The computational cost of extraction is counted separately.

	\subsection{A specified original output}
	Consider an edge path $e_0,\ldots,e_{T-1}$ through types $v_0,\ldots,v_T$, with $v_T\in\Outputs$ and the fitted coefficients omitted from the notation. Let $Q_T=o^S_{v_T}$ and $Q_t=Q_{t+1}\circ g^S_{e_t}$ denote the suffix responses for the remaining high-level computation, and let $\Lambda_t$ be a certified Lipschitz bound for $Q_t$ on $Z_{v_t}$ in the maximum norm. Both systems are initialized with $z^{(0)}=\alpha^J_{v_0}(x^{(0)})$ and evaluated along the same path. After $t$ steps, the original system is in state $x^{(t)}$ and the high-level program in state $z^{(t)}$.

	\begin{proposition}[Finite-execution response bound]\label{prop:response}
		Under Corollary~\ref{cor:execution}, the terminal outputs satisfy
		\begin{multline*}
			|r_{v_T}(x^{(T)})-o^S_{v_T}(z^{(T)})|\\
			\le \varepsilon_{v_T}^{\rm out}+\delta+
			\sum_{t=0}^{T-1}\Lambda_{t+1}(\varepsilon_{e_t}+\delta).
		\end{multline*}
		If the perturbed initial state remains in $Z_{v_0}$, a discrepancy of at most $\eta_0$ contributes at most $\Lambda_0\eta_0$ additional error. For two admissible executions, the error in their response difference is bounded by the sum of the corresponding response bounds.
	\end{proposition}
	Invariance of the high-level boxes guarantees that every composition of original and high-level steps in the proof below is well defined. If the response is a two-token log probability ratio, its sign in the original decoder is certified whenever the estimated contrast exceeds its error bound in magnitude. Another specification is needed to explain a sampled token or the truth of generated text.

	\paragraph{A discovery instance at the original decoder readout.}\label{sec:normalizer}
	The terminal-normalization construction in Appendix~\ref{app:normalizer} retains the original vocabulary contrast and its positive normalization denominator. Under the stated semantic factorization and domain assumptions, one squared-norm feature is necessary and sufficient within the supplied library, and its readout is affine in the unknown coefficients. This construction provides an exact worked instance of this specification at the terminal decoder readout.

	\subsection{Proof of Corollary~\ref{cor:execution}}
	\begin{proof}
		For a scalar transition residual $R_{e,j}$, the pre-relaxation constraints are $R_{e,j}-\varepsilon_e\le0$ and $-R_{e,j}-\varepsilon_e\le0$. Relaxed feasibility gives $|R_{e,j}|\le\varepsilon_e+\delta$. Taking the maximum over coordinates gives the stated bound. The same argument yields the corresponding terminal-response bounds.
		
		For domain invariance, relaxed feasibility of the two inequalities in \eqref{eq:invariance} gives
		\begin{equation}\label{eq:boxproof}
			\begin{gathered}
				\underline z_{\dst(e),j}\le g^S_{e,j}(z;\theta)
				\le\overline z_{\dst(e),j}\\
				(z\in Z_{\src(e)}).
			\end{gathered}
		\end{equation}
		All successor coordinates therefore belong to the destination box. Independently certified extraction containment places the initial high-level state in its declared box, and induction then shows that every subsequent high-level state remains in the corresponding declared box. Applying Proposition~\ref{prop:bicriteria} to this combined constraint family gives the stated two-tolerance cost conclusion.
	\end{proof}
	The upper and lower box faces are part of the supplied template specification. They can be chosen separately for different selectors, since their dimensions differ. Discovery may enumerate a finite family of proposed boxes as part of its syntax. It does not synthesize arbitrary invariant sets without a specified representation and verification procedure. A feasibility comparison before relaxation then includes the choice of box as well as the choice of program.
	
	Only extraction containment and low-level domain preservation are prerequisites. For a polynomial instance they can themselves be checked semialgebraically. For a smooth decoder on compact boxes, they can be certified using verified bounds on the output ranges when those bounds are sufficiently tight. A failed conservative enclosure is not a proof that actual containment fails. It should prevent a claimed certificate, not silently change the domain.
	
	\subsection{Proof of Proposition~\ref{prop:response}}
	\begin{proof}
		Let $\hat z^{(t)}=\alpha^J_{v_t}(x^{(t)})$ denote the extracted state along the low-level run. By the certified extraction containment, $\hat z^{(t)}\in Z_{v_t}$. Each high-level update maps its source box into the corresponding destination box, so every suffix function $Q_t$ is well defined on $Z_{v_t}$. By definition, $Q_t=Q_{t+1}\circ g^S_{e_t}$. Therefore
		\begin{equation}\label{eq:telescoping}
			\begin{split}
				&r_{v_T}(x^{(T)})-Q_0(\hat z^{(0)})\\
				&\enspace=r_{v_T}(x^{(T)})-o^S_{v_T}(\hat z^{(T)})\\
				&\enspace+\sum_{t=0}^{T-1}
				\bigl[Q_{t+1}(\hat z^{(t+1)})-Q_{t+1}(g^S_{e_t}(\hat z^{(t)}))\bigr].
			\end{split}
		\end{equation}
		The equality follows by canceling consecutive $Q_t(\hat z^{(t)})$ terms. Each bracket has magnitude at most $\Lambda_{t+1}(\varepsilon_{e_t}+\delta)$ by the transition error and the Lipschitz bound on the destination box. The first term is bounded by $\varepsilon_{v_T}^{\rm out}+\delta$. Since $z^{(0)}=\hat z^{(0)}$, the high-level run gives $Q_0(\hat z^{(0)})=o^S_{v_T}(z^{(T)})$, proving the stated bound.
		
		If the initialized high-level state is another point of $Z_{v_0}$ at distance at most $\eta_0$ from $\hat z^{(0)}$, its suffix response differs by at most $\Lambda_0\eta_0$. This contributes an additional error of at most $\Lambda_0\eta_0$. For two runs, the triangle inequality together with the two individual response bounds gives the stated bound on their response difference.
	\end{proof}
	An initialization error bound requires the perturbed initial state to remain in the supplied box. If an implementation introduces further numerical errors in evaluating a high-level update, \rev{the executed map itself} must satisfy the invariance and error specification. An additional verified rounding-error allowance can be included, with the invariance requirements tightened accordingly. \rev{Floating-point execution needs its own certificate, beyond that of the mathematical program.}
	
	\subsection{What else a causal statement requires}
	To certify a semantic intervention, finding an executable high-level program is insufficient. For a high-level intervention $\iota$, a corresponding low-level implementation $\iota_{\rm low}$ must be provided and separately verified to satisfy $\alpha^J\circ \iota_{\rm low}=\iota\circ\alpha^J$, or a suitable approximate analogue. With such an implementation, Proposition~\ref{prop:response} can be applied before and after the intervention to bound the resulting response difference. Such verified interventions are required for causal claims about individual retained variables.
	
	\section{Worked algebraic examples}\label{app:examples}
	
	\subsection{A selected program whose full feature set is not linearly closed}
	On $\R^3$, let $F(x_0,x_1,x_2)=(x_0+x_1^2,2x_1,x_2^2)$, $s(x_0,x_1,x_2)=x_0$, and $r=x_0$. Consider optional functions $f_1=x_1^2$ and $f_2=\exp(x_2)$. For $J=\{1\}$,
	\begin{equation}\label{eq:closedexample}
		\begin{gathered}
			\alpha^J(x_0,x_1,x_2)=(x_0,x_1^2),\\
			g(z_1,z_2)=(z_1+z_2,4z_2),\; o(z_1,z_2)=z_1.
		\end{gathered}
	\end{equation}
	Direct substitution verifies these two exact identities. The entire span of $1,x_0,x_1^2,\exp(x_2)$ is not invariant under composition with $F$. Otherwise, $\exp(x_2^2)$ would be a linear combination of these four functions. Setting $x_0=x_1=0$ gives $\exp(x_2^2)=\theta_1+\theta_2\exp(x_2)$ for all real $x_2$, but letting $x_2$ tend to negative infinity gives a contradiction. Therefore, no matrix representation propagates every candidate feature, even though a subset of these features has an exact executable representation.
	
	The greatest admissible selector in this example can be larger than $\{1\}$. Indeed, $\exp(x_2)$ determines $x_2$, and thus its own successor value. The first synthesis stage concerns information sufficiency, while the second asks which selected state has a formula in the prescribed language and at what cost. It need not retain every coordinate that survives deletion.
	
	\subsection{A nonlinear update with no finite linear invariant lift}
	Let $X=[0,1]$ and $F(x)=x^2$, with semantic map and response both equal to $x$. The extractor $\alpha(x)=x$ has the polynomial update $g(z)=z^2$ and identity readout. Suppose a finite-dimensional vector space $W$ of functions on $[0,1]$ contains $x$ and is invariant under $f\mapsto f\circ F$. Then, by invariance and induction, $x^{2^i}\in W$ for every nonnegative integer $i$. These functions are linearly independent because a finite linear combination is a polynomial with distinct degrees, and a polynomial vanishing on an interval has all coefficients zero. This contradicts finite dimension.
	
	This conclusion applies to a single reused transition and a time-homogeneous invariant linear function space. For a prescribed finite horizon, a stage-dependent lift can contain the finitely many powers required along that horizon. Therefore, this example only distinguishes the present nonlinear program class from time-homogeneous finite-dimensional linear lifting.
	
	\subsection{Information sufficiency without polynomial expressibility}
	On $[-1,1]$ with identity transition, let $s(x)=x^3$ and $r(x)=x$. Since $x\mapsto x^3$ is injective, there is no state-pair obstruction to a semantic-only high-level program. Its response is the real cube-root function. Suppose a polynomial $P$ satisfies $P(x^3)=x$ on this interval. Expanding $P(x^3)$ yields only powers with degrees divisible by three, so the coefficient of $x$ is zero. Equality on an interval implies equality as polynomials, contradicting the unit coefficient of $x$ on the right-hand side. This holds at every finite polynomial degree.
	
	\section{Limits of finite observations and of syntax bounds}\label{app:limits}
	\subsection{Sampling alone is not exact verification}
	For a nonempty open subset of $\R^n$, let $\xi_1,\ldots,\xi_{N_{\rm eval}}$ be any finite set of evaluation points and let $d_{\rm der}$ be any finite derivative order. The nonzero polynomial
	\begin{equation}\label{eq:finitepolynomial}
		P_*(x)=\prod_{j=1}^{N_{\rm eval}}\norm{x-\xi_j}_2^{2(d_{\rm der}+1)}
	\end{equation}
	vanishes at these points with all derivatives up to order $d_{\rm der}$. It is not identically zero on this open set. For an adaptive finite observation procedure, run it on the zero function and use the resulting finite query set in this construction. Since the responses are identical, the procedure follows the same query sequence on $P_*$. An exact identity verifier therefore cannot be implemented with only finite observations and unrestricted analyticity.
	
	This argument does not apply if a degree bound and a grid that uniquely determines polynomials of that degree are given, as in Proposition~\ref{prop:grid}, or if a sound symbolic verifier can obtain the complete expression. It also does not preclude approximate certification with a known modulus and a finite cover. These three types of evidence answer different questions.
	
	\subsection{A finite syntax is a substantive restriction}
	A finite syntax requires a finite library of primitives and extractors and finite structural bounds such as expression size, degree, and coefficient-sharing patterns. The $p_S+1$ synthesis bound also requires affine dependence on the unknown coefficients, and every minimum-cost claim is relative to this declared syntax.
	
	\subsection{Relation to empirical program discovery}
	Observed trajectories can propose selectors or programs, but every claim here relies on exact or certified numerical verification. Heuristic failure does not establish infeasibility or optimality.
	
	\section{Experimental setup and complete results}\label{app:experiments}
	\subsection{Hardware, arithmetic, and reporting}\label{app:arithmetic}
	Experiment 3 used an NVIDIA GeForce RTX 4090 GPU for training, and Experiment~6 used it for the forward passes of the pretrained decoders. All certification, combinatorial search, and the remaining experiments ran on the CPU. Table~\ref{tab:arithmetic} specifies the numerical representations.
	\begin{table*}[t]
		\centering
		\small
		\begin{tabular}{@{}p{0.15\linewidth}p{0.77\linewidth}@{}}
			\toprule
			Experiment & Arithmetic and execution\\
			\midrule
			1 & Arbitrary-precision rational polynomial coefficients and linear systems (Python \texttt{Fraction}, SymPy \texttt{Rational}). Z3 nonlinear real-arithmetic queries. CPU execution, with no FP32/FP64 approximation in the logical tests.\\
			2 & Exact rational tolerances and grid spacings. Arbitrary-precision integer point counts. Floating-point logarithms and decimal CSV fields are summaries only. CPU execution.\\
			3 & FP64 training in PyTorch (\texttt{torch.float64}) on the RTX 4090. FP64 least-squares comparison in NumPy. Frozen weights are rounded to rational values, after which polynomial dependence, coefficient matching, and zero-residual tests use exact rational arithmetic on the CPU.\\
			4 & Finite tables contain only exactly representable zero--one values. Clause generation, selector verification, and combinatorial optimization use exact discrete comparisons\rev{, with no numerical tolerance}. CPU execution.\\
			5 & Rationalized Experiment~3 weights, exact rational polynomial arithmetic, Z3 nonlinear real-arithmetic fiber queries, and SymPy rational linear algebra. No retraining is performed. CPU execution.\\
			\rev{6} & \rev{Released GPT-2 and SmolLM2-1.7B weights run in PyTorch FP32 (\texttt{torch.float32}, TF32 disabled) on the RTX 4090. Semantic values, responses, and the pair search use FP64 in NumPy on the stored FP32 states. Each selected pair is re-checked in exact rational arithmetic on the stored FP32 values, with rigorous rational bounds on the square roots.}\\
			\bottomrule
		\end{tabular}
		\caption{Arithmetic used by the experiments. Decimal summaries and timing measurements are not inputs to exact acceptance or rejection decisions.}
		\label{tab:arithmetic}
	\end{table*}
	All reported results are taken from the recorded CSV outputs. Experiment 1 reports one run per algebraic instance. Experiment 3 reports ten separately seeded tasks, each with one trained network. Means and sample standard deviations use the stated set of instances. No greatest admissible selector exists when the admissibility test fails. The remaining candidates in the failed run are an intermediate selection and are excluded from the statistics for greatest admissible selections. Solver decisions, symbolic identities, and numerical prediction errors are reported separately.
	
	\subsection{Experiment 1: instances, synthesis, and query counts}\label{app:exp1}
	The five instances have one given semantic coordinate and one scalar response. Candidate libraries and degree bounds were fixed before running the search. All transition maps have degree at most two, although candidate coordinates and substituted template residuals can have higher degree.
	
	\begin{table}[t]
		\centering
		\small
		\setlength{\tabcolsep}{3pt}
		\begin{tabular}{@{}lrrlrr@{}}
			\toprule
			& Fiber & Tem- & & Calls/ & Time\\
			Instance & queries & plates & Outcome & bound & (s)\\
			\midrule
			Square update & 2 & 2 & Accepted & $6/7$ & 0.122\\
			Affine readout & 2 & 1 & Rejected & $5/5$ & 0.048\\
			Feature deletion & 5 & 1 & Accepted & $5/5$ & 0.035\\
			Greatest vs. & 4 & 4 & Accepted & $7/10$ & 0.180\\
			\quad minimum\\
			Auxiliary update & 3 & 4 & Accepted & $8/10$ & 0.147\\
			\bottomrule
		\end{tabular}
		\caption{Exact discovery. Fiber queries count scalar tests\rev{. Calls}/bound gives the final template's identity-verifier calls and $p_S+1$ bound. Times are single-run CPU wall times.}
		\label{tab:exp1-main}
	\end{table}
	
	\paragraph{Square update.}
	On $X=[0,1]$, take $F(x)=x^2$, $s(x)=r(x)=x$, and an empty auxiliary library. The allowed update and output degrees are one, two, and three. The degree-one template is rejected, and the degree-two template is accepted.
	
	\paragraph{Affine readout.}
	On $X=[-1,1]$, take $F(x)=x$, $s(x)=x^3$, $r(x)=x$, and an empty auxiliary library. This instance allows only degree-one formulas in the extracted coordinate. The selector is admissible because $x^3$ is injective, but the affine response template is rejected. This is formula-class infeasibility, not missing state information.
	
	\paragraph{Feature deletion.}
	On $X=[-1,1]^3$, take $F(x_0,x_1,x_2)=(x_0,x_2,x_2)$, $s(x_0,x_1,x_2)=r(x_0,x_1,x_2)=x_0$, and the single candidate $x_1$. Degrees one and two are allowed. Z3 returns the source pair $(0,0,1/2)$ and $(0,0,0)$, whose extracted states agree when $x_1$ is retained, but their successor $x_1$ values differ. The algorithm deletes $x_1$ and accepts the semantic-only identity program.
	
	\paragraph{Greatest versus minimum selection.}
	On $X=[-1,1]^2$, take identity dynamics, $s(x_0,x_1)=x_0$, $r(x_0,x_1)=x_1$, and candidates $x_1$ and $x_1^3$, with degrees one through three. The greatest admissible selection is $\{x_1,x_1^3\}$. All tested semantic-only templates fail. The first accepted template retains only $x_1$, with degree one.
	
	\paragraph{Auxiliary update.}
	Take the polynomial map $F(x_0,x_1)=(x_0+x_1^2,2x_1)$, $s(x_0,x_1)=r(x_0,x_1)=x_0$, and the candidate $x_1^2$, with degrees one through three. Verification queries use the test box $[-1,1]^2$. The accepted program is $(z_1,z_2)\mapsto(z_1+z_2,4z_2)$, with response $z_1$. This test box is not invariant. Since the residual polynomials vanish on a full-dimensional box, these identities extend to $\R^2$, where $F$ is a valid self-loop. Therefore, this run certifies only the global polynomial identities.
	
	\paragraph{Exact synthesis and certificates.}
	For each selector, each scalar formula is a linear combination of all monomials up to its declared degree, including a constant term. The semantic successor, each retained auxiliary successor, and the response use separate coefficient blocks, and $p_S$ counts all these unknown coefficients. Selectors are searched by auxiliary-coordinate count, with ties broken by library order, and within each selector by increasing degree. The returned programs minimize the auxiliary-coordinate count among the declared templates, and their reported degrees are the first feasible degrees tested for their selectors.
	
	The coefficient solver uses exact rational linear algebra. Each counterexample-guided proposal satisfies the accumulated state equations. Nonzero polynomial residuals are checked using Z3 \texttt{nlsat}, with a 60-second timeout per scalar solver query. Rational witnesses are obtained from degree-dependent tensor grids, as in Proposition~\ref{prop:grid}. An identically zero coefficient representation is accepted directly. Fiber queries check for the existence of two states that agree under the current extractor but differ on some required target. No timeout or unknown result counts as a proof of infeasibility. Inconsistent coefficient systems are reduced by deleting unnecessary equations. The reported certificate size is the number of equations in the reduced subsystem. These are solver and arithmetic checks.
	
	The CSV fiber counter records one call per scalar target. Theorem~\ref{thm:greatest} instead counts a complete round, which checks the current selection until a counterexample is returned or all obligations hold. Table~\ref{tab:exp1-rounds} lists these two quantities separately. Similarly, one identity-verifier call in Table~\ref{tab:exp1-templates} checks a complete coefficient proposal, possibly inspecting several scalar residuals. It is this proposal count that is compared with $p_S+1$. Across the five instances, the $52$ identity-verifier calls averaged $9.3$ ms each, including exact linear solves and certificate reduction between calls, and the $16$ scalar fiber queries averaged at most $3.1$ ms each.
	\begin{table*}[t]
		\centering
		\small
		\begin{tabular}{@{}lrrrll@{}}
			\toprule
			Instance & Candidates $N$ & Rounds & Scalar queries & Greatest & Returned\\
			\midrule
			Square update & 0 & 1 & 2 & $\varnothing$ & $\varnothing$\\
			Affine readout & 0 & 1 & 2 & $\varnothing$ & None in syntax\\
			Feature deletion & 1 & 2 & 5 & $\varnothing$ & $\varnothing$\\
			Greatest vs.\ minimum & 2 & 1 & 4 & $\{x_1,x_1^3\}$ & $\{x_1\}$\\
			Auxiliary update & 1 & 1 & 3 & $\{x_1^2\}$ & $\{x_1^2\}$\\
			\bottomrule
		\end{tabular}
		\caption{State-selection counts in Experiment 1. Empty sets denote semantic-only selections.}
		\label{tab:exp1-rounds}
	\end{table*}
	\begin{table*}[t]
		\centering
		\small
		\begin{tabular}{@{}llrrrrrl@{}}
			\toprule
			Instance & Auxiliary set & Degree & $p_S$ & Calls & Bound & Certificate & Outcome\\
			\midrule
			Square update & $\varnothing$ & 1 & 4 & 3 & 5 & 3 & Rejected\\
			& $\varnothing$ & 2 & 6 & 6 & 7 & 0 & Accepted\\
			Affine readout & $\varnothing$ & 1 & 4 & 5 & 5 & 3 & Rejected\\
			Feature deletion & $\varnothing$ & 1 & 4 & 5 & 5 & 0 & Accepted\\
			Greatest vs.\ minimum & $\varnothing$ & 1 & 4 & 4 & 5 & 2 & Rejected\\
			& $\varnothing$ & 2 & 6 & 4 & 7 & 2 & Rejected\\
			& $\varnothing$ & 3 & 8 & 4 & 9 & 2 & Rejected\\
			& $\{x_1\}$ & 1 & 9 & 7 & 10 & 0 & Accepted\\
			Auxiliary update & $\varnothing$ & 1 & 4 & 2 & 5 & 2 & Rejected\\
			& $\varnothing$ & 2 & 6 & 2 & 7 & 2 & Rejected\\
			& $\varnothing$ & 3 & 8 & 2 & 9 & 2 & Rejected\\
			& $\{x_1^2\}$ & 1 & 9 & 8 & 10 & 0 & Accepted\\
			\bottomrule
		\end{tabular}
		\caption{Every tested template in Experiment 1. Calls are identity-verifier proposal checks\rev{. Bound} is $p_S+1$. Certificate size is zero for an accepted template and otherwise counts scalar equations in a reduced inconsistent subsystem.}
		\label{tab:exp1-templates}
	\end{table*}
	
	\subsection{Experiment 2: exact cover-size calculation}\label{app:exp2}
	This experiment \rev{only} calculates the size of a prescribed tensor grid. We use the reference box $[-1,1]^{d_{\rm res}+1}$ and the supplied reference modulus $\omega_{\rm ref}(\eta)=\eta$ in the maximum norm. The additional coordinate accounts for the extra state dimension suggested by the normalization example.
	
	To keep variation below $\delta/16$, a covering radius $\delta/16$ and grid spacing at most $\delta/8$ suffice under this reference modulus. The exact point count, denoted by $N_{\rm grid}$, is
	\begin{equation}\label{eq:experimental-grid-count}
		N_{\rm grid}(d_{\rm res},\delta)
		=\left(\left\lceil\frac{16}{\delta}\right\rceil+1\right)^{d_{\rm res}+1}.
	\end{equation}
	The two tolerances therefore require 1601 and 16001 points per coordinate, respectively. All powers and the comparison with the predeclared budget of $10^8$ points are evaluated as arbitrary-precision integers. The scientific notation in Table~\ref{tab:exp2-grid} is rounded for display\rev{. Full} integer counts are retained in the CSV file.
	\begin{table}[t]
		\centering
		\small
		\begin{tabular}{@{}rrrr@{}}
			\toprule
			$d_{\rm res}$ & State dimension & $\delta=10^{-2}$ & $\delta=10^{-3}$\\
			\midrule
			4 & 5 & $1.052\times10^{16}$ & $1.049\times10^{21}$\\
			8 & 9 & $6.911\times10^{28}$ & $6.876\times10^{37}$\\
			16 & 17 & $2.983\times10^{54}$ & $2.955\times10^{71}$\\
			32 & 33 & $5.558\times10^{105}$ & $5.456\times10^{138}$\\
			\bottomrule
		\end{tabular}
		\caption{Point counts for the specified reference grid. Every entry exceeds the declared $10^8$-point budget.}
		\label{tab:exp2-grid}
	\end{table}
	For both tolerances, the first tested residual width exceeding the budget is four. This limitation belongs to the stated exhaustive grid and budget. This result shows that this exhaustive cover is far too large to implement.
	
	\subsection{Experiment 3: training and discovery protocol}\label{app:exp3}
	We use seeds 101, 211, 307, 401, 503, 601, 701, 809, 907, and 1009. Each seed defines a distinct masked teacher--student regression task. The state is $x=(x_0,\ldots,x_5)\in[-1,1]^6$. Both teacher and student use two bias-free linear layers separated by an elementwise square, with six hidden units. A connection mask specifies which weights can be nonzero. The second-layer mask is diagonal. Each hidden unit receives one input with probability $0.75$ and two distinct inputs with probability $0.25$. These sets of input indices, called supports, are sampled without replacement. The semantic output's support is sampled from indices zero through four, while other supports may also include index five. This allows dependence on the unavailable coordinate to propagate through required auxiliary updates. The student shares the sampled masks with its teacher. The masks are not learned.
	
	The task generator uses the instance seed plus 777. The teacher's nonzero first-layer weights are sampled from $\{\pm1/4,\pm3/8,\pm1/2,\pm5/8\}$. Its diagonal output weights are sampled from $\{1/2,5/8,3/4\}$ and reduced as needed to meet the configured output bound $4/5$. No branch of the task generator conditions on a discovery result. The saved instance-structure CSV records all sampled supports.
	
	For each instance, 4096 training states and 4096 validation states are sampled uniformly from the state box using the instance seed plus 10000. Targets are the teacher's six-dimensional outputs. The student is trained for 2500 full-batch Adam steps with learning rate $0.02$, no weight decay, and mean squared error over all coordinates. First-layer weights are initialized from a zero-mean normal distribution with standard deviation $0.35$. Second-layer diagonal entries start at $0.5$. The final iterate is used. Validation data do not select the extractor, template, or training checkpoint.
	
	Training on the RTX 4090 uses \texttt{torch.float64}, deterministic PyTorch algorithms, and deterministic cuDNN settings, with cuDNN benchmarking and TF32 disabled. Before importing PyTorch, the cuBLAS workspace configuration is set to \texttt{:4096:8}. Exact certification is performed after training, with the effective masked weights rounded to multiples of $1/4096$. When the sum of the absolute polynomial coefficients of an output exceeds $4/5$, the prescribed rational output-rescaling rule is also applied. Discovery is performed on the resulting fixed rational-coefficient map. The coefficient-sum bound certifies that each output has absolute value at most $4/5$ throughout $[-1,1]^6$, so this map preserves the declared state box.
	
	The given semantic map is the coordinate projection $s(x)=x_0$, and the auxiliary candidates are the degree-one monomials $x_1,x_2,x_3,x_4$. Coordinate $x_5$ is unavailable. This experiment specifies no separate response, so $\Outputs$ is empty. The required targets are the semantic successor $s\circ F$ and the successors of the retained candidates. For a coordinate projection on the full box, a polynomial is constant on each extractor fiber exactly when its simplified polynomial expression uses only retained variables. The selector verifier uses this exact dependence test. When an omitted variable appears, it constructs a pair witness on the rational grid with coordinate values $-1/2,0,1/2$, where the two states of the witness differ only in this variable. For the degree-two targets in this experiment, three nodes per variable suffice. The deletion loop rechecks the current state after each deletion. For the coordinate-projection and quadratic-polynomial setting used in the experiment, this procedure gives exact verification.
	
	The remaining selectors are searched by auxiliary-coordinate count, then degree (one before two), then library order. Each update coordinate has independent coefficients for all monomials of total degree at most the selected degree, including a constant. Feasibility is decided by exact polynomial coefficient matching and, independently, by the counterexample-guided loop of Algorithm~\ref{alg:program} with the identity verifier of Experiment~1 on $[-1,1]^6$. Both run on every template built from subsets of the greatest admissible selector, $122$ templates in all. For polynomial templates, the identity on the box is equivalent to finitely many linear equations in the coefficients. Coefficient matching solves them all at once, while the loop collects one equation per counterexample. The loop checks the $p_S+1$ proposal bound, and its rejection certificates are reduced by deleting unnecessary equations. Each rejection certificate had two or three equations.
	
	\paragraph{Instance-level outcomes.}
	Table~\ref{tab:exp3-instances} lists all ten outcomes. Seven instances have exact programs, and three have no admissible selector in the library. For each accepted program, the residual polynomial is identically zero in exact rational arithmetic. Three accepted programs require no auxiliary coordinate, one requires one, and three require two. All seven have degree two. On these seven feasible instances, the auxiliary count is $1.00\pm1.00$, and the number of templates rejected before acceptance is $7.57\pm6.92$. Templates removed by selector preprocessing are not included in the latter count.
	\begin{table*}[t]
		\centering
		\small
		\begin{tabular}{@{}rllrrrl@{}}
			\toprule
			Seed & Greatest auxiliary set & Minimum auxiliary set & Rounds & Queries & Rejections & Outcome\\
			\midrule
			101 & $\{x_1,x_2\}$ & $\varnothing$ & 3 & 11 & 1 & Exact\\
			211 & $\{x_1,x_2,x_4\}$ & $\{x_1,x_4\}$ & 2 & 8 & 12 & Exact\\
			307 & $\{x_1,x_3,x_4\}$ & $\{x_3,x_4\}$ & 2 & 7 & 13 & Exact\\
			401 & --- & --- & 2 & 3 & --- & Infeasible\\
			503 & --- & --- & 2 & 6 & --- & Infeasible\\
			601 & --- & --- & 2 & 5 & --- & Infeasible\\
			701 & $\{x_1,x_2,x_3,x_4\}$ & $\{x_2\}$ & 1 & 5 & 7 & Exact\\
			809 & $\{x_1,x_3,x_4\}$ & $\varnothing$ & 2 & 7 & 1 & Exact\\
			907 & $\varnothing$ & $\varnothing$ & 5 & 9 & 1 & Exact\\
			1009 & $\{x_1,x_2,x_3,x_4\}$ & $\{x_1,x_4\}$ & 1 & 5 & 18 & Exact\\
			\bottomrule
		\end{tabular}
		\caption{Experiment 3 outcomes. Sets list auxiliary coordinates only\rev{, and} $\varnothing$ means the supplied semantic coordinate alone suffices. A dash denotes that no admissible selector exists, not an empty admissible selector. Rounds and queries distinguish complete selector-verification rounds from scalar dependence checks. Rejections count searched templates before acceptance.}
		\label{tab:exp3-instances}
	\end{table*}
	For example, seed 401 first loses $x_1$ because its successor depends on unavailable $x_5$. The semantic successor then becomes undetermined because it depends on $x_1$. Seeds 503 and 601 fail likewise after removing $x_4$ and $x_3$, respectively. These are information-level obstructions. Conversely, seed 701 shows that the greatest admissible selection need not minimize storage. All four candidates can be updated, but the returned program requires only $x_2$.
	
	\paragraph{Numerical comparison and timing.}
	For each accepted selector and template, an unconstrained NumPy FP64 least-squares fit uses 12000 independently sampled training states and 12000 test states, with random seed equal to the instance seed plus 1000003. Both sets are uniform on the same box, and the targets are the rationalized network's exact update polynomials evaluated numerically. Across the seven feasible instances, the aggregate test root-mean-square error is $(5.07\pm3.07)\times10^{-17}$, and the mean per-instance maximum absolute test error is $(2.26\pm1.80)\times10^{-16}$. These fits are numerically accurate but are not checked by the exact identity checker. The advantage of exact synthesis here is certification.
	
	Across all ten instances, before rationalization, validation mean squared error relative to the teacher has mean $8.21\times10^{-10}$ and sample standard deviation $2.56\times10^{-9}$. After rationalization, it is $(1.38\pm2.93)\times10^{-9}$. The largest latter error is $9.70\times10^{-9}$. On the GPU, training took $9.98\pm0.72$ s per network. On the CPU, averaged over the $122$ templates, a coefficient-matching check took $11.2$ ms per template, and a run of the counterexample-guided loop took $25.6$ ms.
	
	\paragraph{Certified execution of the trained networks.}
	The rationalization error above is not a bound on the difference between a trained floating-point network and its rationalized version, but the argument of Proposition~\ref{prop:response} provides one. Its proof requires a one-step error bound, invariance of the high-level boxes, and Lipschitz bounds on the high-level suffix maps. Since floating-point weights are rational numbers, a trained network and its rationalized version are quadratic maps with known coefficients. On $[-1,1]^6$, the one-step gap in a coordinate is at most the $\ell_1$ distance between the coefficient vectors of the two outputs. We add a standard bound on floating-point rounding and take the largest result over the retained coordinates as the one-step tolerance $\varepsilon_e$. Thus, the exact program for the rationalized map is a program for the trained map, with one-step error at most $\varepsilon_e$. Each rationalized output is a weighted square of a linear form, with coefficient sum at most $4/5$, so it maps the box into itself. On the box, the $\ell_1$ norm of its gradient is at most the sum of its absolute coefficients weighted by monomial degree, hence at most $8/5$. We write $\kappa$ for the largest such bound over the retained coordinates. Thus, each high-level update keeps $[-1,1]^{d_v}$ invariant and is $\kappa$-Lipschitz in the maximum norm. The trained map keeps $[-1,1]^6$ invariant whenever its own coefficient sums are at most one, which we check exactly. Treating the semantic coordinate as the response, the telescoping argument of Proposition~\ref{prop:response} with tolerance $\varepsilon_e$ and $\delta=0$ bounds the semantic error after $T$ steps by
	\[
	\varepsilon_e\sum_{t=0}^{T-1}\kappa^{t}\le\frac{5}{3}\,\varepsilon_e\Big(\Big(\frac{8}{5}\Big)^{T}-1\Big).
	\]
	When $\kappa<1$, this bound is below $\varepsilon_e/(1-\kappa)$ at every horizon. Table~\ref{tab:exp3-cegis} lists the results. Six of the seven programs satisfy $\kappa<1$, and their bounds are below $1.9\times10^{-4}$ at every horizon. Over $100000$ trajectories from uniform initial states, for six of the seven networks, the largest one-step error over the retained coordinates matches $\varepsilon_e$ to three digits. For each network, the observed semantic error drops below $10^{-6}$ within three steps because these maps contract states toward the origin, a contraction not used by the worst-case Lipschitz bound.
	\begin{table*}[t]
		\centering
		\small
		\setlength{\tabcolsep}{8pt}
		\rev{\begin{tabular}{@{}rrrrrrrrr@{}}
				\toprule
				Seed & Calls & $p_S+1$ & Loop (ms) & Matching (ms) & $\varepsilon_e$ & Observed, $T=1$ & $\kappa$ & Bound, $T=10$\\
				\midrule
				101 & 4 & 4 & 43.6 & 14.3 & 9.70 & 9.70 & 0.488 & 18.9\\
				211 & 10 & 31 & 22.5 & 9.1 & 8.96 & 8.96 & 0.488 & 17.5\\
				307 & 13 & 31 & 25.3 & 9.2 & 19.7 & 11.6 & 1.500 & 2232\\
				701 & 7 & 13 & 24.2 & 12.2 & 2.27 & 2.27 & 0.211 & 2.88\\
				809 & 4 & 4 & 30.4 & 11.8 & 3.94 & 3.94 & 0.141 & 4.58\\
				907 & 4 & 4 & 17.8 & 2.9 & 2.92 & 2.92 & 0.391 & 4.79\\
				1009 & 10 & 31 & 22.3 & 11.6 & 6.63 & 6.63 & 0.390 & 10.9\\
				\bottomrule
		\end{tabular}}
		\caption{\rev{Counterexample-guided synthesis and certified execution for the seven feasible networks of Experiment~3. Calls gives the identity-verifier calls of Algorithm~\ref{alg:program} for the accepted minimum template. Loop and matching give mean times per template over all templates built from subsets of the greatest admissible selector. The last four columns give the one-step tolerance $\varepsilon_e$, the largest one-step error over the retained coordinates observed on $100000$ trajectories, the Lipschitz constant $\kappa$ of the program, and the bound on the semantic error after ten steps. Errors and bounds are in units of $10^{-5}$.}}
		\label{tab:exp3-cegis}
	\end{table*}
	
	\paragraph{Scope of the trained-network experiment.}
	This experiment tests exact state selection and executable formulas for controlled sparse polynomial networks with given coordinate semantics. The observed $7/10$ feasibility rate applies only to these ten constructed instances.
	
	\subsection{Experiment 4: finite-table construction and controls}\label{app:exp4}
	
	\paragraph{Instance generation.}
	We generated simple undirected graphs with $|V_H|\in\{8,12,16,20,32,48\}$ vertices and edge probability $p_{\rm edge}\in\{0.2,0.5\}$, using instance seeds $1000,\ldots,1009$ for each configuration. For instance seed $\sigma$, NumPy's \texttt{default\_rng} was initialized with
	\[
	\sigma+100000|V_H|+\operatorname{int}(1000p_{\rm edge}).
	\]
	Unordered vertex pairs were visited lexicographically and included independently with probability $p_{\rm edge}$. Each graph was converted to the finite restriction of the construction in Appendix~\ref{app:dynamic-hardness}, with $\zeta\in\{0,1\}$. This gave $120$ systems, each with $4+4|E_H|$ states, $|V_H|+1$ auxiliary candidates, one involutive transition, and a constant response. The implementation represented each one-hot label by its integer identifier. Candidate values and the remaining semantic coordinate were stored in FP64 but took only the exactly representable values zero and one. Therefore, state comparisons used exact equality, without a numerical tolerance.
	
	\paragraph{Selection and independent checks.}
	The implementation grouped states by semantic value and examined every unordered pair within each group. Differences in successor semantics generated mandatory clauses, while differences in optional successor coordinates generated conditional clauses. Duplicate clauses and tautologies were removed. Minimum-cardinality selection was solved directly from these generated clauses using branch-and-bound with unit propagation. Greedy feasible completions provided upper bounds, and sets of pairwise disjoint active positive requirements provided lower bounds. Independently, the minimum vertex-cover size was computed by an exact maximum-clique search on the complement graph, using greedy-coloring bounds. For the $40$ instances with at most $12$ vertices, exhaustive enumeration of auxiliary selections provided an additional check. Agreement required a valid returned selector and the same optimal cardinality. Different optimal selections were allowed.
	
	\paragraph{Controls and results.}
	The mandatory-only control removed optional-successor clauses, keeping the state table, semantics, and candidate library unchanged. Its selected coordinates were then checked under the original transition, including their own successor requirements. A second control replaced the transition with identity and regenerated the complete clause set. We also used Algorithm~\ref{alg:selector} to obtain the greatest admissible selection.
	
	All $120$ original systems satisfied $\min |J|=1+\tau(H)$, and all $40$ exhaustive checks agreed with the optimum. The mandatory-only control selected the single forced auxiliary coordinate in each instance, but its successor failed the original fiber condition. The empty selector was admissible under identity transitions, while the greatest selectors of the original systems retained the full library. The saved records contain graph seeds, instance sizes, clause counts, selected coordinates, control outcomes, search-node counts, and computation times.
	
	\subsection{Experiment 5: alternative feature libraries and program classes}\label{app:exp5}
	
	\paragraph{Frozen networks and libraries.}
	We reconstructed the ten rationalized transitions of Experiment~3 using the saved weight numerators and denominators, without retraining or modifying the weights. The state domain remained $[-1,1]^6$, with semantic coordinate $s(x)=x_0$. We compared the base library $\{x_1,x_2,x_3,x_4\}$, the cubed library $\{x_1^3,x_2^3,x_3^3,x_4^3\}$, and their union. The first two libraries followed coordinate order. The union library used the order $x_1,x_1^3,x_2,x_2^3,x_3,x_3^3,x_4,x_4^3$. Coordinate $x_5$ remained unavailable. The required targets are those of Experiment~3, with no separate response. Therefore, this comparison changed the given feature representation while preserving the underlying transition and semantics.
	
	\paragraph{State sufficiency and structural recognition.}
	For each network, we computed determining families for the semantic successor and the four base-coordinate successors. Each scalar fiber query used Z3 nonlinear real arithmetic with exact rational coefficients. The constraints required two states in the declared box that agree on the semantic coordinate and selected features but differ on the target. Unsatisfiability certified determinacy, while satisfiability refuted it. Each query had a $60$-second timeout, and the run terminated upon an unknown result without declaring infeasibility. No query returned an unknown result, and the $391$ queries used to recover the determining families averaged $1.45$ ms each. The determining families were recovered by searching subsets in increasing cardinality, using upward closure to include supersets of established determining sets.
	
	Since cubing is injective over the reals, equality of a cubed coordinate is equivalent to equality of its base coordinate. The same equivalence holds for their successor values. Therefore, the implementation reused the base determining families when evaluating the other libraries, mapping each selector to the coordinates for which it retained at least one representation. It enumerated all $16$, $16$, and $256$ selectors in the base, cubed, and union libraries, respectively. From the admissible selectors, it computed minimum cardinalities, all inclusion-minimal selections, the greatest selection, and whether the intersection of all admissible selections was itself admissible.
	
	We also ran the recognizer of Algorithm~\ref{alg:recognize} on each base-library target and compared its supportedness decision, intersection, and structural-condition decision with the enumerated determining family. All $50$ target checks agreed, with at most six logical queries per target. These counts are separate from the queries used to recover the complete determining families.
	
	\paragraph{Polynomial programs and transformed constructions.}
	For each library, admissible selectors were searched by auxiliary-coordinate count, then polynomial degree, then library order. The tested degrees were one and two. Each successor formula used all monomials in the retained state up to the tested total degree, with a separate coefficient block. After substituting the extractor, feasibility reduced to exact rational polynomial coefficient matching, implemented using Python \texttt{Fraction} and SymPy rational linear algebra. Over the three libraries, coefficient matching took $3.2$ ms per template on average across $64$ templates.
	
	For the transformed construction, we first fixed the coefficients of a verified degree-two base program. Each retained cubed coordinate was converted to its base coordinate by the fixed real cube-root operation. The semantic and auxiliary successors were then computed by the base program, with each successor stored in cubed form cubed again. Verification checked the base polynomial identities and the resulting auxiliary-successor identities using exact rational coefficients. The polynomial expressions after coordinate recovery have degree at most six. This is an upper bound for the constructed expressions. Both the polynomial search and the transformed construction were evaluated without a new single-state counterexample-guided synthesis run.
	
	\begin{table*}[t]
		\centering
		\small
		\setlength{\tabcolsep}{5.5pt}
		\rev{\begin{tabular}{@{}llrrrrrrrrr@{}}
				\toprule
				& & & \multicolumn{3}{c}{Bound at $K_\psi=$} & \multicolumn{4}{c}{Certificate at $K_\psi=100K_{\rm ref}$} & \\
				\cmidrule(lr){4-6}\cmidrule(lr){7-10}
				Decoder & Tokens & Corr. & $K_{\rm ref}$ & $10K_{\rm ref}$ & $100K_{\rm ref}$ & $|s(x)-s(x')|$ & $r(x)$ & $r(x')$ & Ratio & Groups (\%)\\
				\midrule
				GPT-2 & he/she & 0.987 & 2.39 & 2.22 & 2.16 & 0.0044 & 2.89 & 7.32 & 3.23 & 89.7\\
				GPT-2 & is/was & 0.989 & 2.10 & 2.10 & 2.03 & 0.0069 & $-6.68$ & $-2.46$ & 2.34 & 87.9\\
				GPT-2 & the/a & 0.989 & 3.45 & 3.38 & 3.05 & 0.0343 & 10.91 & 4.06 & 2.93 & 83.6\\
				GPT-2 & in/on & 0.987 & 2.65 & 2.47 & 2.24 & 0.0161 & 9.24 & 4.41 & 2.33 & 84.2\\
				GPT-2 & and/or & 0.982 & 4.46 & 4.20 & 4.02 & 0.0007 & 6.21 & 14.27 & 2.62 & 91.1\\
				GPT-2 & his/her & 0.989 & 2.41 & 2.34 & 2.22 & 0.0126 & 2.37 & 7.10 & 3.60 & 90.2\\
				GPT-2 & first/last & 0.985 & 3.75 & 3.53 & 3.20 & 0.0035 & $-8.07$ & $-1.58$ & 4.00 & 90.8\\
				GPT-2 & are/were & 0.988 & 1.86 & 1.82 & 1.68 & 0.0070 & $-2.06$ & $-5.58$ & 2.28 & 89.8\\
				\midrule
				SmolLM2 & he/she & 0.974 & 4.92 & 4.69 & 4.12 & 0.0807 & 2.84 & 11.63 & 4.09 & 97.6\\
				SmolLM2 & is/was & 0.987 & 4.05 & 3.59 & 2.97 & 0.0258 & 2.40 & 8.52 & 3.54 & 92.6\\
				SmolLM2 & the/a & 0.986 & 4.59 & 3.92 & 3.33 & 0.0817 & $-4.15$ & $-11.37$ & 2.74 & 92.5\\
				SmolLM2 & in/on & 0.978 & 3.70 & 3.38 & 2.75 & 0.0502 & 2.07 & 7.91 & 3.83 & 95.0\\
				SmolLM2 & and/or & 0.977 & 4.27 & 4.01 & 3.70 & 0.1036 & 13.25 & 5.16 & 2.57 & 97.3\\
				SmolLM2 & his/her & 0.988 & 4.25 & 3.84 & 3.42 & 0.1073 & 9.58 & 2.03 & 4.73 & 94.4\\
				SmolLM2 & first/last & 0.981 & 5.04 & 4.17 & 3.65 & 0.0396 & 9.29 & 1.71 & 5.43 & 96.3\\
				SmolLM2 & are/were & 0.987 & 3.64 & 3.21 & 3.05 & 0.0541 & 9.00 & 2.53 & 3.55 & 93.0\\
				\bottomrule
		\end{tabular}}
		\caption{\rev{Rejection certificates of Experiment~6 for GPT-2 small ($266{,}400$ states) and SmolLM2-1.7B ($284{,}160$ states). Corr.\ is the Pearson correlation of $s$ and $r$ over the states. Each bound, in logits and rounded down, is an exact lower bound on the error that every $K_\psi$-Lipschitz readout of $s$ makes on one of two states. The next four columns describe the two states $x$ and $x'$ of the certificate at $K_\psi=100K_{\rm ref}$, and Ratio is the ratio of their normalization denominators. Groups is the share of groups of $100$ states adjacent in $s$ whose two extreme responses certify an error of at least $0.1$ logits at $K_\psi=K_{\rm ref}$.}}
		\label{tab:exp6}
	\end{table*}
	
	\begin{table*}[t]
		\centering
		\small
		\begin{tabular}{@{}llrrrrr@{}}
			\toprule
			& & \multicolumn{2}{c}{Error bound} & \multicolumn{3}{c}{Two states}\\
			\cmidrule(lr){3-4}\cmidrule(l){5-7}
			Decoder & Tokens & $s$ & $\chi$ & Distance & $r(x)$ & $r(x')$\\
			\midrule
			GPT-2 & he/she & 0.94 & 5.02 & 0.0009 & $-1.92$ & 1.08\\
			GPT-2 & is/was & 1.48 & 5.30 & 0.0016 & $-2.40$ & 0.92\\
			GPT-2 & the/a & 1.41 & 4.59 & 0.0022 & 2.54 & $-1.91$\\
			GPT-2 & in/on & 1.63 & 5.45 & 0.0006 & $-1.02$ & 1.91\\
			GPT-2 & and/or & 0.74 & 4.88 & 0.0098 & $-2.63$ & 1.59\\
			GPT-2 & his/her & 0.89 & 5.18 & 0.0044 & $-1.68$ & 2.21\\
			GPT-2 & first/last & 1.11 & 5.36 & 0.0035 & 3.05 & $-2.60$\\
			GPT-2 & are/were & 1.43 & 4.95 & 0.0008 & $-1.82$ & 1.28\\
			\midrule
			SmolLM2 & he/she & 2.04 & 10.33 & 0.0015 & $-3.91$ & 3.72\\
			SmolLM2 & is/was & 2.26 & 10.65 & 0.0029 & $-3.64$ & 2.95\\
			SmolLM2 & the/a & 2.29 & 10.67 & 0.0001 & $-6.44$ & 3.47\\
			SmolLM2 & in/on & 2.53 & 10.57 & 0.0012 & $-2.67$ & 4.67\\
			SmolLM2 & and/or & 1.83 & 10.39 & 0.0013 & $-3.95$ & 3.22\\
			SmolLM2 & his/her & 0.97 & 10.28 & 0.0004 & 2.74 & $-1.93$\\
			SmolLM2 & first/last & 1.65 & 10.49 & 0.0017 & $-5.03$ & 4.31\\
			SmolLM2 & are/were & 1.92 & 10.71 & 0.0006 & 2.49 & $-3.65$\\
			\bottomrule
		\end{tabular}
		\caption{Rejection certificates of Experiment~6 on the last MLP layer of the two decoders. The retained variables are $s$ and the squared norm $\chi$, calculated from the input vector of that layer, and each variable is in units of its own standard deviation. The two columns of Error bound represent the lower bound, rounded down, on the error that any update with a slope not exceeding $100$ would make on $s$ and $\chi$ after that layer on at least one of two states. The three columns of Two states describe two other states $x$ and $x'$ for each token pair, where Distance is the larger of their differences in the two retained variables, rounded up. $r$ is the logit difference of the decoder's output on each state, positive if the decoder prefers the first token and negative if it prefers the second token.}
		\label{tab:exp6mlp}
	\end{table*}

	\begin{table*}[t]
		\centering
		\small
		\begin{tabular}{@{}rrrrrp{1em}rrr@{}}
			\toprule
			& \multicolumn{2}{c}{GPT-2} & \multicolumn{2}{c}{SmolLM2} & & & \multicolumn{2}{c}{SmolLM2}\\
			\cmidrule(lr){2-3}\cmidrule(lr){4-5}\cmidrule(l){8-9}
			Layer & Bound & Groups (\%) & Bound & Groups (\%) & & Layer & Bound & Groups (\%)\\
			\midrule
			1 & 2.42 & 99.7 & 3.97 & 95.3 & & 13 & 1.18 & 98.2\\
			2 & 0.91 & 98.0 & 3.69 & 93.5 & & 14 & 1.00 & 98.0\\
			3 & 0.96 & 98.0 & 1.02 & 98.8 & & 15 & 0.97 & 98.3\\
			4 & 1.03 & 97.9 & 0.99 & 98.6 & & 16 & 1.24 & 98.5\\
			5 & 0.80 & 98.0 & 1.11 & 98.5 & & 17 & 1.35 & 98.4\\
			6 & 0.90 & 97.9 & 1.18 & 98.4 & & 18 & 1.45 & 98.3\\
			7 & 0.93 & 97.9 & 1.27 & 98.3 & & 19 & 1.80 & 98.5\\
			8 & 0.88 & 97.7 & 2.22 & 97.9 & & 20 & 1.30 & 96.2\\
			9 & 0.82 & 97.1 & 1.58 & 98.0 & & 21 & 1.72 & 97.5\\
			10 & 0.79 & 96.4 & 1.24 & 98.1 & & 22 & 1.07 & 97.2\\
			11 & 0.57 & 96.4 & 1.12 & 98.1 & & 23 & 0.97 & 96.5\\
			12 & 0.74 & 96.6 & 1.34 & 98.0 & & 24 & 0.97 & 97.8\\
			\bottomrule
		\end{tabular}
		\caption{Rejection certificates of Experiment~6 at each MLP layer of both decoders. Bound is the lower bound, in standard deviations, on the error that any update with a slope not exceeding $100$ will make on $s$ after that layer for at least one of two states. Groups is the proportion of groups that certify an error of at least $0.1$ standard deviations on $s$ when the slope does not exceed $1$, with each group consisting of $100$ states where both retained variables are similar. Both columns are taken as the minimum value among the $8$ token pairs and rounded down.}
		\label{tab:exp6layers}
	\end{table*}
	
	\paragraph{Results and interpretation.}
	All three libraries had admissible selectors for the same seven networks and gave the same minimum auxiliary-state sizes, with mean $1.00\pm1.00$ across these seven instances. The base-library search reproduced the accepted selectors and degrees from Experiment~3. Polynomial templates of degree at most two had programs for all seven feasible base-library instances but only three cubed-library instances. The latter were precisely the semantic-only cases. The cube-root constructions provided verified programs for the other four feasible cubed-library instances.
	
	In the union library, seeds $211,307,701,1009$ had respectively $4,4,2,4$ inclusion-minimal admissible selectors and no least selector. Seeds $101,809,907$ still had the empty least selector, although some supported optional targets failed the intersection-closure condition. The semantic-only programs did not need to retain these targets. These results distinguish a condition sufficient for a least selector from its necessity, and distinguish preservation of state information from expressibility in a fixed polynomial class. The saved outputs record target checks, selector families, program outcomes, structural-condition comparisons, and agreement with the frozen-network results from Experiment~3.
	
	\subsection{Experiment 6: rejection certificates on pretrained decoders}\label{app:exp6}
	\paragraph{Models, text, and states.}
	We used the released weights of GPT-2 small and SmolLM2-1.7B without fine-tuning. The final normalization of GPT-2 is a LayerNorm over $768$ coordinates, and that of SmolLM2 is an RMSNorm over $2048$ coordinates. The text is the test split of raw WikiText-2. Its non-empty lines were tokenized, concatenated, and cut into non-overlapping windows of $256$ tokens, each starting with the beginning-of-sequence token, giving $1110$ windows for GPT-2 and $1184$ for SmolLM2. A state is the input of the final normalization at one of the positions $16$ to $255$ of a window. The declared domain is the finite set of these states, $266{,}400$ for GPT-2 and $284{,}160$ for SmolLM2.  An MLP layer, along with its normalization and residual connection, transforms one residual vector into the next at each position, so its output is entirely determined by that single input vector. We recorded the input and output vectors of each MLP layer at the same positions, and the domain of each layer is the finite set of all its input vectors. GPT-2 has $12$ MLP layers, while SmolLM2 has $24$, and the output vector of the last MLP layer is the input of the final normalization.
	
	\paragraph{Semantics, candidate, and response.}
	Two tokens are fixed. Their readout direction is the difference of their unembedding rows, multiplied coordinatewise by the gain of the final normalization. We instantiate Appendix~\ref{app:normalizer} as follows. Under RMSNorm, the residual vector is the state itself, and under LayerNorm, the state minus the mean of its coordinates. The explicit part $u_{\rm res}$ is the coordinate of the residual vector along the readout direction, $C_{\rm sem}$ is the Euclidean norm of this direction, and $\rho$ is the squared norm of the remaining part. The constants are $m=1$, $a_{\rm out}=1$, $\epsilon_{\rm norm}=10^{-5}$, and $d_{\rm res}=768$ or $2048$. The offset $b_{\rm out}$ is the inner product of the unembedding-row difference with the bias of the normalization, which is zero under RMSNorm.  For the input and output vectors of each MLP layer, we use the same computation to obtain $s$ and the $\chi$ in Eq.~\eqref{eq:nativecandidate}.
	
	\paragraph{\rev{Certificates.}}\rev{We use Proposition~\ref{prop:mainpairerror} in the form of Eq.~\eqref{eq:nearerror}, with target $r$ and extractor $s$. For two states $x$ and $x'$, every $K_\psi$-Lipschitz readout $\psi$ of $s$ errs on one of them by at least
		\[
		\tfrac12\max\{0,|r(x)-r(x')|-K_\psi|s(x)-s(x')|\}.
		\]
		After sorting the states by $s$, a linear scan finds the pair of states that maximizes this bound. At a fixed normalization denominator, the decoder's own readout is affine in $s$, and its slope is the inverse of the denominator of Eq.~\eqref{eq:nativecontrast}. Let $K_{\rm ref}$ be the largest such slope over the states of a decoder, which is $0.214$ for GPT-2 and $0.0665$ for SmolLM2. We searched at $K_\psi=K_{\rm ref}$, $10K_{\rm ref}$, and $100K_{\rm ref}$. Each selected pair was re-checked in exact rational arithmetic on the stored FP32 states and parameters, with rigorous rational bounds on the square roots. Replacing $r$ by the FP32 outputs of the decoder changes no bound in Table~\ref{tab:exp6}. A certificate depends on its two states alone, so every domain that contains them inherits the rejection.}
	
	\paragraph{Certificates on the MLP layers.}
	For each MLP layer, the extractor gives $(s,\chi)$ of the layer's input vector and the target is $s$ or $\chi$ of the layer's output vector. The variables differ widely in magnitude, so each variable is divided by its own standard deviation across all states. Proposition~\ref{prop:mainpairerror} gives a lower bound of the same form, except that $|s(x)-s(x')|$ is replaced by the larger of the differences in the two retained variables. We take $K_\psi=100$ as the upper limit of the update slope, because the slope of the linear update fitted by least squares in these units does not exceed $2.13$ at any layer. After sorting the states by the sum of the two retained variables, a divide-and-conquer search will find a pair of states that maximizes this lower bound. We also did the same search with the probability of the first token relative to the second token, $1/(1+e^{-r})$, as the target. This is how the states in the three columns of Two states in Table~\ref{tab:exp6mlp} were found. Each pair of selected states was also re-checked in exact rational arithmetic. Each decoder only needs to be run once from loading the weights to the exact checks, with GPT-2 taking $18$ minutes and SmolLM2 taking $66$ minutes.
	
	\paragraph{Results.}
	Table~\ref{tab:exp6} lists these certificates. Each token pair in both decoders has a certificate at all three Lipschitz constants, with the smallest bound being $1.68$ logits, a factor of more than five in the odds between the two tokens. For \emph{and/or} in GPT-2 at $K_\psi=100K_{\rm ref}$, the semantic values of the two states are $110.5255$ and $110.5262$, while the decoder outputs logit differences of $6.21$ and $14.27$. The response depends on the state only through $s$ and $\chi$, so two states with nearly equal $s$ but different $r$ must differ in $\chi$. Their normalization denominators differ by a factor of $2.62$ in this example and by at least $2.28$ in each row of the table. Therefore, each certificate is the state pair of Appendix~\ref{app:normalizer} on real decoder states, two residual vectors that nearly agree on $u_{\rm res}$ but differ in $\rho$. Retaining $\chi$ removes this obstruction, because $r$ is then the template of Eq.~\eqref{eq:nativetemplate} with $\theta_1=1$ and $\theta_2=b_{\rm out}$.
	
	Such state pairs are common. We sorted the states by $s$ and split them into consecutive groups of $100$, discarding the incomplete last group. At $K_\psi=K_{\rm ref}$, for each token pair, the two states with the largest and smallest responses in a group certify an error of at least $0.1$ logits in over $83\%$ of the groups for GPT-2 and over $92\%$ for SmolLM2. The semantic value is also a strong predictor of the response. Their Pearson correlation ranges from $0.974$ to $0.989$ across token pairs. Such a high correlation does not reveal the missing state, while a certificate of two states does. 
	
	Table~\ref{tab:exp6mlp} lists the certificates on the last MLP layer. The minimum lower bounds on $s$ and $\chi$ are $0.74$ and $4.59$ standard deviations in GPT-2, and $0.97$ and $10.28$ standard deviations in SmolLM2. Taking \emph{the/a} in GPT-2 as an example, there are two states before this layer where $s$ is $9.47$ and $9.51$ and $\chi$ is $35997$ and $36034$. They are almost identical in these two variables, but the logit differences of the decoder output are $2.54$ and $-1.91$. Therefore, the last MLP layer uses information that these two variables do not retain, and this information is sufficient to change the token preferred by the decoder.
	
	Such state pairs are also common. We first sorted the states by $s$ and then by $\chi$, grouping states with similar values in both variables into groups of $100$. With $K_\psi=1$, we calculated the lower bound using the two states with the largest and smallest target values in each group. For each token pair, over $96\%$ of the groups certify that the error is at least $0.1$ standard deviations on $s$. Over $97\%$ of the groups certify the same error on $\chi$.
	
	The results for the other MLP layers on $s$ are similar. Table~\ref{tab:exp6layers} lists each MLP layer for both decoders. Updates must correctly calculate both retained variables simultaneously, so the error on $s$ is sufficient to reject them. There are certificates for each token pair across all $36$ MLP layers, with the smallest lower bound being $0.57$ standard deviations. For each token pair at each layer, more than $93\%$ of the groups certify an error of at least $0.1$ standard deviations on $s$. Therefore, at any MLP layer in either of the two decoders, updates with a slope not exceeding $100$ cannot accurately calculate the $s$ after that layer from $s$ and $\chi$.

	\section{Full decoder-readout construction}\label{app:normalizer}
	Consider the terminal normalization of a fixed decoder \rev{at its final position. The low-level state keeps part of the final residual vector explicitly as $u_{\rm res}$ and keeps the remaining part only through its squared norm $\rho\ge0$, so $\|u_{\rm res}\|_2^2+\rho$ is the squared norm of the whole residual, whose width is $d_{\rm res}$.} Let the supplied semantics be $s=C_{\rm sem}u_{\rm res}\in\R^m$ and let the vocabulary contrast have the form
	\begin{equation}\label{eq:nativecontrast}
		\begin{gathered}
			r(u_{\rm res},\rho)=
			\frac{a_{\rm out}^\trans s}{\sqrt{(\norm{u_{\rm res}}_2^2+\rho)/d_{\rm res}+\epsilon_{\rm norm}}}\\
			+b_{\rm out},\; \epsilon_{\rm norm}>0,
		\end{gathered}
	\end{equation}
	with all displayed coefficients fixed by the decoder and the semantic map. The numerator assumption is substantive. The contrast must factor through the given semantics. This construction concerns \rev{only} a terminal response with one output type and no outgoing edges.
	
	Let the source domain be a compact semialgebraic set containing two states with the same $u_{\rm res}$, different admissible values of $\rho$, and $a_{\rm out}^\trans s\ne0$. \rev{In the decoder they are two residual vectors that agree on the explicit part and differ in the norm of the remaining part.} They agree semantically and differ in response, so the mandatory pair clause rejects the empty auxiliary selection. Supply the single candidate
	\begin{equation}\label{eq:nativecandidate}
		\chi(u_{\rm res},\rho)=\norm{u_{\rm res}}_2^2+\rho.
	\end{equation}
	The selected state $(s,\chi)$ supports the readout template
	\begin{equation}\label{eq:nativetemplate}
		o(z;\theta)=
		\frac{\sum_{i=1}^{m}\theta_i z_i}
		{\sqrt{z_{m+1}/d_{\rm res}+\epsilon_{\rm norm}}}
		+\theta_{m+1},
	\end{equation}
	which is nonlinear in the state and affine in $m+1$ coefficients\rev{, with} $(\theta_1,\ldots,\theta_m)=a_{\rm out}$ and $\theta_{m+1}=b_{\rm out}$ \rev{exact}. When the constants and domains satisfy Corollary~\ref{cor:semialgebraic}, the synthesis loop recovers a verified instance in at most $m+2$ identity-verifier calls. The one-feature selector is minimal within this library because the only smaller selector carries the pair obstruction. The instance has a known solution by construction and verifies that the specification recovers the decoder operation with its normalization intact. The guarantee therefore depends on retaining the original normalization and vocabulary map\rev{. Extending} the interface to earlier transitions introduces additional identity obligations and may require further features.
	
	\section{Reproducibility statement}
	
	Proofs and verification details are provided in Appendices~B--H, and Appendix~K reports the experimental protocols and detailed results for all \rev{six} experiments. The source code and recorded outputs used for all six experiments are available from the authors on request.
\end{document}